\RequirePackage{fix-cm}
\documentclass[10pt,a4paper]{article}

\usepackage[T1]{fontenc}
\usepackage[utf8]{inputenc}
\usepackage{tgpagella}
\usepackage{inconsolata}
\usepackage{amsmath,amssymb}
\usepackage{microtype}
\usepackage[
  left=25mm,
  right=25mm,
  top=24mm,
  bottom=20mm,
  headheight=23pt,
  headsep=22pt,
  footskip=25pt
]{geometry}
\usepackage{graphicx}
\usepackage{booktabs,tabularx}
\usepackage[section]{placeins}
\usepackage[font=footnotesize,labelfont=bf,skip=4pt]{caption}
\usepackage{subcaption}
\usepackage[table]{xcolor}
\usepackage{fancyhdr}
\usepackage{marvosym}
\usepackage[numbers,sort&compress]{natbib}
\usepackage[
  colorlinks=true,
  linkcolor=blue,
  citecolor=blue,
  urlcolor=blue,
  breaklinks=true,
  pdfencoding=auto,
  psdextra
]{hyperref}

\hypersetup{
  pdftitle={FinixDoc 2.0: Reliable Parsing and Evidence-Grounded Understanding of Financial Documents},
  pdfauthor={Guoliang Xu, Pengyue Lu, Zhuoran Zhao, Yunfei Du, Hang Wang, Yadong Li, Wenkang Huang, Xingzhong Xu, Xiao Xu},
  pdfsubject={FinixDoc 2.0 technical report}
}

\newcommand{\reportdate}{2026-12-25}

\newcommand{\reporttitle}{%
  \begingroup
  \centering
  {\fontsize{14.4}{16}\selectfont\bfseries
    FinixDoc 2.0: Reliable Parsing and Evidence-Grounded\\
    Understanding of Financial Documents\par}
  \vspace{11pt}
  {\fontsize{10}{12}\selectfont
    \textbf{Guoliang Xu}\textsuperscript{*},
    \textbf{Pengyue Lu}\textsuperscript{*},
    \textbf{Zhuoran Zhao}\textsuperscript{*},
    \textbf{Yunfei Du}\textsuperscript{*}\\
    \textbf{Hang Wang}, \textbf{Yadong Li}, \textbf{Wenkang Huang},
    \textbf{Xingzhong Xu}\textsuperscript{\(\ddagger\)},
    \textbf{Xiao Xu}\textsuperscript{\Letter}\\
    \textsuperscript{*}Equal contribution.\quad
    \textsuperscript{\(\ddagger\)}Project lead.\quad
    \textsuperscript{\Letter}Corresponding author.\\
    Ant Group, Hangzhou, China\\
    \Letter\ \href{mailto:suyan.xx@antgroup.com}{\textcolor{black}{\texttt{suyan.xx@antgroup.com}}}\par}
  \vspace{9pt}
  {\fontsize{10}{12}\selectfont
    \url{https://huggingface.co/datasets/inclusionAI/FinixDocBench}\par}
  \endgroup
}

\newenvironment{reportabstract}{%
  \par\vspace{7pt}
  {\centering\fontsize{12}{14}\selectfont\bfseries Abstract\par}
  \vspace{7pt}
  \begin{list}{}{%
    \setlength{\leftmargin}{24pt}%
    \setlength{\rightmargin}{24pt}%
    \setlength{\topsep}{0pt}%
    \setlength{\parsep}{4pt}%
  }
  \item\relax
  \fontsize{9.5}{11.2}\selectfont
}{%
  \end{list}
}

\begin{document}

\reporttitle

\begin{reportabstract}
Misreading content or mismatching evidence in financial documents---where numbers and clauses carry strict business meanings---can distort analytical conclusions. Effective processing must therefore faithfully preserve the original content and structure while grounding downstream judgments and calculations in traceable source evidence. We propose \textbf{FinixDoc 2.0}, which combines the document parsing model \textbf{FinixDoc-VL} with \textbf{Agentic FinixDoc}, an agent execution framework for complex financial document understanding, balancing reliable parsing with evidence-grounded comprehension.
In version 2.0, FinixDoc-VL strengthens post-training and targets repetitive generation in full-page transcription. On \textbf{FinixDocBench}, the 0.8B-parameter FinixDoc-VL achieves an overall score of \textbf{86.57} (out of 100), ranking first among the compared models. For inference performance, we apply a speculative decoding strategy for acceleration, achieving a \textbf{3.54$\times$} speedup over autoregressive decoding. To enhance hard-case training and speed up model iteration, offline case evaluation and online parser are organized into a recursive self-improvement pipeline that trades tokens for accuracy, enabling co-evolution between online and offline stages.
In addition, built upon FinixDoc-VL's transcription outputs, Agentic FinixDoc links every cited passage and numerical value used in calculations to its location in the source document, and verifies citations upon answer submission so that both conclusions and computation steps are auditable and traceable. We release a complex financial document benchmark covering ultra-long insurance policy terms and massive cash-value tables. Compared with other general-purpose agent architectures, Agentic FinixDoc balances answer accuracy and evidence completeness on this benchmark.
\end{reportabstract}

\begin{figure}[!ht]
  \centering
  \includegraphics[width=0.80\textwidth]{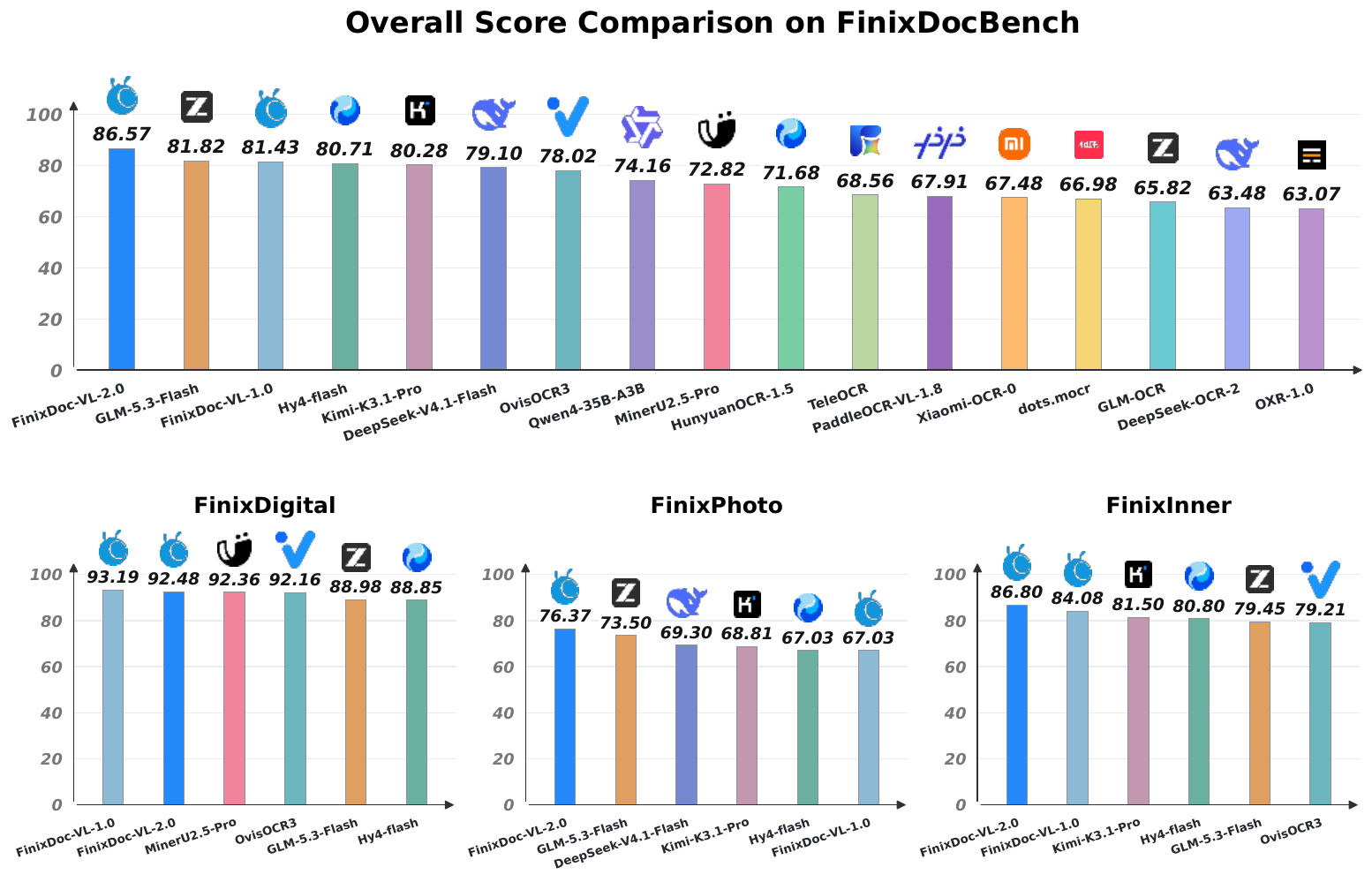}
  \caption{\textbf{Public score comparison on FinixDocBench.}
    Lower panels show each subset's top six models.
    Our model is FinixDoc-VL-2.0.}
  \label{fig:finixdocbench-comparison}
\end{figure}

\clearpage
\section{Introduction}
\label{sec:introduction}

Financial statements, research reports, contracts, and business vouchers record the facts on which financial analysis and business decisions depend. The amounts, units, and clauses in these documents carry precise business semantics, and their scope of applicability is often jointly delimited by table headers, footnotes, section hierarchies, and conditional statements. Misreading a single amount, misaligning a column of data, or omitting an applicable condition can change downstream conclusions. Financial document processing must therefore satisfy two requirements simultaneously: faithfully restoring the content and structure of the source document, and ensuring that judgments and computations based on the document can be traced back to specific evidence in the original text.

Consider querying the cash value of an insurance policy. A single document may contain multiple tables that apply to different entry ages, premium payment terms, and coverage amounts. Even if the system correctly transcribes the number in the target cell, it must still confirm the applicability conditions of that table, the row and column in which the value resides, and the conversion units stipulated in the table notes. When a question concerns policy validity or benefit restrictions, the system must further associate the table with clauses, definitions, and exceptions located far away in the document. This process relies not only on recognizing local text and numbers, but also on the ability to search for evidence in a task-driven manner, determine applicability relationships, and organize computations. Answers should retain this evidence so that business users can audit every value retrieval and every judgment.

Vision-language models provide a unified modeling foundation for financial document processing: they can transcribe document images directly into structured content comprising body text, headings, and tables~\cite{niu2025mineru25,poznanski2025olmocr2}. Real-world financial documents, however, still pose difficulties for reliable use. Blur, distortion, and occlusion introduced by photography and scanning amplify fine-grained recognition errors in names, specialized terminology, and dense numeric fields. Whole-page autoregressive generation can also fall into loops of repeated rows, repeated paragraphs, or empty cells, exhausting the output budget and leaving subsequent page content missing. At the same time, extremely long clauses and oversized tables may exceed the model's single-pass input budget, while the evidence required for a complete answer may be widely separated. Simply handing parsed text to a downstream model still leaves the problems of locating relevant regions, verifying evidence applicability, and preserving the provenance of computations.

In FinixDoc 1.0~\cite{wang2026finixdoc}, we introduced the Document Parsing Capability Matrix, which organizes parsing scenarios by visual quality and document scale. Guided by this matrix, we focused on improving recognition accuracy on low-quality document images. Although FinixDoc-VL achieved state-of-the-art results on FinixDocBench at the time, substantial room for improvement remained. It scored 67.03 on camera-captured documents (FinixPhoto), compared with 93.19 on digitally native documents (FinixDigital). One obstacle to further progress was the time needed to prepare new training data. Our Data Factory still relied heavily on experts to verify and correct annotations, slowing each round of model development.

These observations led us to design FinixDoc 2.0, the next generation of our system, around two central questions. First, how can we continually improve parsing accuracy and suppress decoding loops while reducing the need for manual review and keeping inference efficient? Second, how can we organize parsed content so that downstream models can retrieve evidence on demand, use it in calculations, and trace each conclusion back to the source document?

To continuously obtain high-quality hard examples, we organize offline verification and model training into a recursive self-improvement (RSI) loop. Financial document annotation involves judgments that require a consistent standard---interpreting blurred text, determining table boundaries, and recognizing legitimate repetition---making page-by-page human review costly. We store expert rules, exceptions, and adjudicated cases as on-demand loadable skills. Under the constraints of an evaluation harness, a general-purpose agent repeatedly crops, magnifies, and compares difficult regions, trading additional offline computation for more thorough verification. Parsing errors confirmed by adjudication are corrected and incorporated into the training set, while misjudgments by the verification agent are used to revise skills, which are re-enabled only after passing regression tests on historical cases. Each correction thus both supplements the training data and accumulates experience reusable in subsequent verification. As each new parser version exposes new hard cases, data production and model training iterate in alternation, and the tools and annotation skills can be reused as document types expand.

With the RSI pipeline in place, we use the verified examples it produces to further train FinixDoc-VL, the core document parser of FinixDoc 2.0. The model transcribes each page into Markdown and represents tables in OTSL7~\cite{lysak2023otsl}, a compact format that preserves row and column boundaries and merged cells while reducing the number of tokens needed for markup. A key challenge in full-page transcription is that repeated rows or empty cells may appear in the source document or arise from a decoding loop. To suppress loops without penalizing legitimate repetition, post-training combines supervised learning on correct transcriptions with an unlikelihood penalty~\cite{welleck2019unlikelihood} applied only to tokens that perpetuate a decoding loop. Reinforcement learning with verifiable page-level rewards~\cite{poznanski2025olmocr2} then jointly optimizes text fidelity, table structure, and reading order. At inference time, DFlash2~\cite{inco2026dflash2} accelerates the transcription of dense tables and long documents through speculative decoding. Following the parallel drafting approach of DFlash~\cite{chen2026dflash}, a lightweight drafter uses the parser's hidden states to propose a block of tokens that the parser verifies in parallel.

For downstream understanding, we propose Agentic FinixDoc, an execution framework together with a reusable set of specialized tools for complex financial documents. FinixDoc-VL performs document transcription; the toolset organizes long images and large tables into searchable, locally readable regions with original-image coordinates; and an external large model performs reasoning and decides which evidence to acquire next. The document index can be reused across subsequent questions, and each localized read produces a position-annotated evidence record. The computation tools require every operand to be linked to evidence and a verbatim source excerpt, so that derived values retain a provenance chain. At answer submission, the framework checks that citations correspond to evidence actually obtained during the current execution, and a read-only reviewer model examines the answer against the evidence, supporting budget-constrained supplementary evidence gathering when doubts arise. These tools and evidence interfaces can also be reused by other agent frameworks, endowing document access, computation, and verification with a traceable execution record.

To evaluate how well systems ground their answers in evidence from complex financial documents, we construct and release a benchmark of 400 question--answer pairs over 200 document images. Each of the two subsets contains 200 questions based on 100 images. The long-image subset requires numerical or temporal reasoning across conditions, definitions, and exceptions in distant sections of insurance policies. The oversized-table subset tests whether systems can select the cash-value table that matches the policy parameters, locate the relevant cells, and perform multi-step calculations despite distractors such as similar values, adjacent tables, and different units. Both subsets include questions that cannot be answered from the available evidence. Adversarially generated questions undergo multiple rounds of model verification and human review. Alongside answer accuracy and evidence completeness, we report the joint pass rate as our primary metric. A response passes only if the answer is correct and its citations cover all necessary evidence.

On FinixDocBench~\cite{wang2026finixdoc}, FinixDoc-VL scores 86.57 out of 100, ranking first among the models evaluated. The gain over FinixDoc 1.0 is largest on camera-captured financial documents (FinixPhoto), where the score rises from 67.03 to 76.37 (+9.34 points). In a controlled comparison on a single NVIDIA H20 GPU, DFlash2 delivers a $3.54\times$ decoding speedup over standard autoregressive decoding. For evidence-grounded question answering, Agentic FinixDoc achieves joint pass rates of 90.0\% on the 200-question long-image subset of our benchmark and 93.33\% on the 150-question public FinanceBench sample~\cite{islam2023financebench}. Both rates are the highest among the four agent harnesses evaluated with the same language model and FinixDoc Toolkit.

The main contributions of this paper are threefold.
\begin{itemize}
  \setlength{\itemsep}{1pt}
  \setlength{\parskip}{1pt}
  \item \textbf{Continuous data iteration and reliable parsing driven by offline verification.}
  We construct an RSI data-production pipeline based on a general-purpose agent, reusable annotation skills, and an evaluation harness, using corrected hard cases for model training and verification misjudgments for skill revision. Combined with post-training and speculative decoding, this improves the accuracy, stability, and efficiency of financial document parsing.

  \item \textbf{An agentic execution framework supporting source-grounded evidence retrieval.}
  We build Agentic FinixDoc, which organizes parsing, localization, localized reading, computation, and citation verification into reusable document operations, enabling an external large model to complete multi-step tasks grounded in evidence from the original text.

  \item \textbf{A benchmark for complex financial document understanding.}
  We release a benchmark comprising 200 document images and 400 question--answer pairs, covering cross-region evidence retrieval in extremely long clauses and parameter matching and multi-step computation in oversized tables. System performance is measured by the joint pass rate of answer correctness and necessary-evidence completeness, which, together with parsing-level evaluation, assesses the capability chain from content restoration to downstream answering.
\end{itemize}

\section{Related Work}
\label{sec:related-work}

\subsection{Document Parsing Models}

Recent document parsing models explore how to coordinate global layout analysis, local recognition, and full-page generation. Dolphin~\cite{feng2025dolphin} first predicts layout elements in reading order and then uses them as anchors for parallel content parsing. MonkeyOCR~\cite{li2025monkeyocr} organizes parsing into structure detection, content recognition, and relation prediction. MinerU2.5~\cite{niu2025mineru25} analyzes a low-resolution page before recognizing native-resolution crops, while PaddleOCR-VL~\cite{cui2025paddleocrvl} combines layout detection with a dynamic-resolution recognition model. These staged designs balance global structure with local detail. In contrast, olmOCR~\cite{poznanski2025olmocr} and HunyuanOCR~\cite{team2025hunyuanocr} directly generate full-page content or task-specific structured outputs, with the latter also unifying text spotting and information extraction. DeepSeek-OCR~\cite{wei2025deepseekocr} investigates compression of textual context through visual encoding, and DeepSeek-OCR 2~\cite{wei2026deepseekocr2} further reorganizes visual information according to image semantics. Together, these approaches examine the relationship between input token budgets and recognition of dense documents.

Post-training and system optimization further improve structured generation. olmOCR 2~\cite{poznanski2025olmocr2} generates documents and unit tests from known HTML sources and uses checks on text, relative table positions, and formulas as reinforcement learning rewards. FireRed-OCR~\cite{wu2026fireredocr} improves structural validity through progressive fine-tuning and format-constrained group relative policy optimization (GRPO). OvisOCR2~\cite{lu2026ovisocr2} applies reinforcement learning to a 4B branch and transfers its capabilities to a 0.8B model through on-policy distillation. For deployment, HunyuanOCR-1.5~\cite{li2026hunyuanocr15} adopts DFlash, while VenusOCR 2.0~\cite{li2026venusocr2} combines atomic OTSL tokens with a parallel drafting module to shorten table sequences and reduce serial decoding steps. PaddleOCR-VL-1.8~\cite{cui2026paddleocrvl18} improves geometric correction of photographed pages, reading order, and long-tail training data, and incorporates document-level post-processing. FinixDoc 1.0~\cite{wang2026finixdoc} improves financial document parsing through adaptation to visually similar characters, domain-specific rewards, and data production with human review. Our work builds on this foundation to improve generation stability, structural completeness, and deployment efficiency, while connecting parsing outputs to task-directed localization, calculation, and citation validation.

\subsection{Recursive Self-Improvement and Feedback-Driven Data Production}

Research on recursive self-improvement converts task feedback into reusable updates to model parameters, prompts, skills, or code. Darwin G\"odel Machine~\cite{zhang2025darwingodel} modifies agent code, validates changes on benchmarks, and maintains an archive of candidate agents to explore alternative evolutionary paths. GEPA~\cite{agrawal2025gepa} reflects on execution trajectories in natural language to propose, evaluate, and combine prompt updates, accumulating experience as reusable instructions. Verification can itself participate in this evolution. RL Tango~\cite{zha2025rltango} interleaves training of a generator and a process-level verifier, allowing verification feedback to evolve alongside generation. CoEvoSkills~\cite{zhang2026coevoskills} couples skill generation with an evolving surrogate verifier and uses independent tests for final assessment. These studies support continued improvement of both generation and verification, and establish verification procedures as an object of feedback-driven revision.

Feedback-driven data production is also increasingly used in document parsing. MinerU2.5~\cite{niu2025mineru25} uses consistency across repeated inference runs to identify hard cases. MinerU2.5-Pro~\cite{wang2026mineru25pro} further introduces cross-model verification and iterative correction through rendering and visual checking. PaddleOCR-VL-1.6~\cite{zhang2026paddleocrvl16} targets regions with unstable model behavior, sparse data coverage, or unreliable supervision. The Agentic Data Flow in HunyuanOCR-1.5~\cite{li2026hunyuanocr15} uses agents for material search, quality verification, and pipeline development, while VenusOCR 2.0~\cite{li2026venusocr2} derives supervision from multi-expert consensus, visual verification, and targeted synthesis. Our work emphasizes accumulating consistent annotation criteria for financial documents and correcting verification errors. Expert rules, exceptions, and adjudicated cases are stored as skills loaded on demand, and general-purpose agents repeatedly crop, magnify, and compare difficult regions within a harness. Corrected parser errors supply training examples, while critic errors guide skill revisions that undergo regression checks on historical cases. Additional offline computation thus produces reusable training data and verification experience, while accumulating rules and examples for new document types.

\subsection{Agentic Document Understanding}

Agentic methods support document understanding across distant regions through iterative retrieval, local reading, and review. MDocAgent~\cite{han2025mdocagent} coordinates multiple agents to integrate textual and visual evidence. DocDancer~\cite{zhang2026docdancer} formulates document question answering as information seeking and trains tool use with synthetic trajectories. DocLens~\cite{zhu2025doclens} first locates relevant pages, then inspects individual elements with layout detection and cropping tools, and produces an answer through sampling and adjudication. DocAtlas~\cite{wei2026docatlas} further treats documents as a mutable interaction environment. Search, reading, note-taking, and review tools maintain a document tree and evidence memory so that subsequent evidence gathering can use previously acquired information. These approaches provide a foundation for multi-step document access and evidence integration using external models.

Financial document research also includes evidence-oriented systems and benchmarks. FinRAGBench-V~\cite{zhao2025finragbenchv} provides financial visual question answering, visual citations, and citation evaluation. FinMRAGBench~\cite{yang2026finmragbench} covers financial analysis across pages and documents and introduces FinMRAGAgent for multi-step tasks through tool invocation. Agentic FinixDoc focuses on ultra-long contractual provisions and oversized tables, organizing regional evidence gathering, numerical calculation, and submission validation into a reusable harness. External large language models perform reasoning and select tools, while the harness records evidence locations in the original images and requires calculation operands to be linked to evidence and source quotations, preserving provenance chains for derived values. We therefore evaluate both answer correctness and the completeness of necessary evidence, assessing whether systems can produce traceable conclusions after identifying the applicable clauses, parameter tables, and units of measurement.

\section{FinixDoc-VL}
\label{sec:finixdoc-vl}

\subsection{A Parser--Critic Framework for Recursive Self-Improvement}
\label{sec:parser-critic}

\begin{figure}[!htbp]
  \centering
  \includegraphics[width=0.85\textwidth]{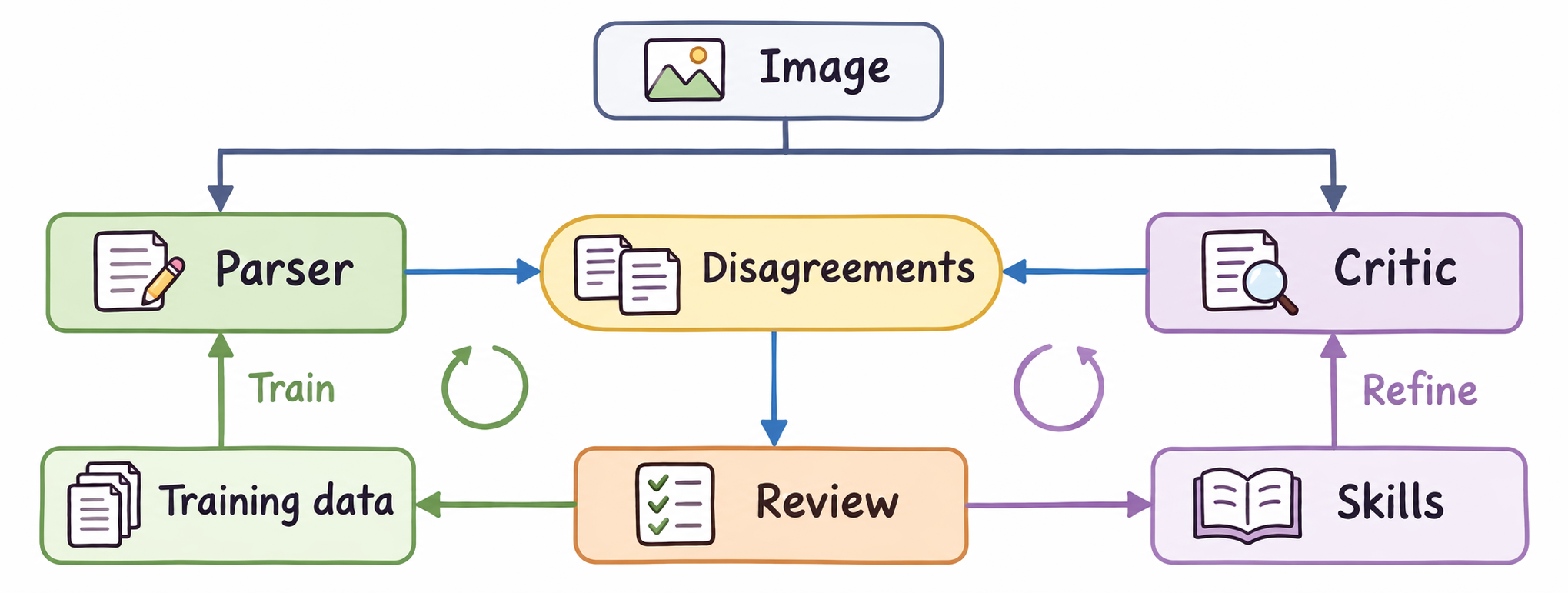}
  \caption{\textbf{Architecture and Parser--Critic co-evolution.} The green loop updates the Parser through corrected training data; the purple loop refines Critic skills using review feedback. Review follows source-image evidence and annotation criteria.}
  \label{fig:parser-critic-architecture}
\end{figure}

We train FinixDoc-VL from Qwen3.5-0.8B and organize online document parsing and offline evaluation into a recursive self-improvement (RSI) process, as illustrated in Figure~\ref{fig:parser-critic-architecture}. The Parser generates structured transcriptions from document images, targeting recognition accuracy, output completeness, and serving efficiency. The Critic combines general-purpose agents, document tools, and annotation skills. It can repeatedly inspect source images offline and produce verified parses, localized disagreements, and the evidence supporting its corrections. The two components improve together through continuous error feedback and alternating updates.

The Parser and Critic process the same page, and their parses are compared to localize disagreements in text, tables, or reading order. These disagreements enter the Review stage, which checks the source image and annotation criteria to attribute errors to the Parser, the Critic, or both. Review findings drive the two update loops shown in the figure. In the Parser loop, corrected examples return as training data, and post-training absorbs this supervision into model parameters. In the Critic loop, feedback on verification errors guides revisions to reusable annotation skills while the base model parameters remain fixed. The loops can run at different frequencies: several rounds of Critic skill revision may precede training a new Parser, which then initiates another round of offline verification. As errors are resolved, recurring disagreements and repeated adjudication become less frequent, allowing intensive verification and review to focus on the remaining inconsistencies.

This feedback mechanism resembles reinforcement learning in which evaluation feedback improves a generation policy~\cite{zha2025rltango}. Parser outputs determine the distribution of errors that the Critic must inspect, and Critic corrections influence the next round of Parser training. It also draws on the self-play principle that interacting participants jointly change subsequent learning conditions~\cite{silver2017alphazero}: improvements on either side alter the disagreements and hard cases encountered in the next round. Here, the Parser learns through parameter updates, the Critic accumulates experience through skill revisions, and source-image evidence and human adjudication provide a shared basis for judgment.

This design organizes data production around generation, verification, feedback, and updates. Compared with dedicated pipelines that separately orchestrate detection, recognition, and correction branches for each document type, it reuses the visual, reasoning, and tool-use capabilities of general-purpose agents. A harness defines execution boundaries, while skills store annotation criteria. New document types or error patterns can be accommodated by adding rules and examples, while reusing tool interfaces and the collaboration process. The central idea is to trade offline tokens for annotation accuracy: the Critic can spend additional computation cropping, magnifying, and comparing difficult regions, then convert verified results into training data. Expert experience can thus be reused in continuous evaluation, and the benefits of additional computation can accumulate in the deployed Parser through training.

\subsection{The Parser: Representation and Post-Training}
\label{sec:parser-training}

FinixDoc-VL post-training addresses content recognition, repetitive generation, and structural fidelity in full-page transcription. Given a page image $x$ and a task prompt $q$, the Parser generates full-page Markdown in reading order, integrating body text, headings, formulas, and tables. Training proceeds through supervised warmup, repetition-aware refinement (UL Refinement), and reinforcement learning with verifiable rewards (RLVR)~\cite{lambert2024tulu3}. These stages establish transcription capabilities, suppress erroneous loops, and optimize full-page parsing quality, respectively.

\begin{figure}[!htbp]
  \centering
  \includegraphics[width=\linewidth]{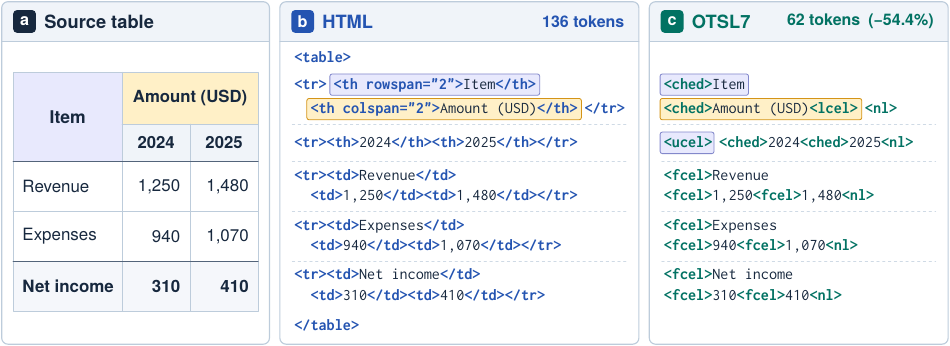}
  \caption{\textbf{HTML and OTSL7 encodings of a synthetic income statement.} The \texttt{<ucel>} marker extends \emph{Item} into the second row, and \texttt{<lcel>} extends \emph{Amount (USD)} across both years. We count tokens with the Qwen3.5 tokenizer, treating each OTSL7 marker as a single token and excluding indentation and line breaks added for display.}
  \label{fig:otsl7-comparison}
\end{figure}

Structural fidelity involves both the organization of page blocks and the relations within each table. At the page level, retaining headings, text, and tables in reading order preserves the context in which values are interpreted. Within a financial table, a correctly recognized amount must also occupy the correct row and column and retain its association with merged headers. We therefore use OTSL7, a seven-marker adaptation of OTSL~\cite{lysak2023otsl}, to serialize the table grid alongside cell text. Atomic tokenizer entries distinguish header cells (\texttt{<ched>}), nonempty and empty data cells (\texttt{<fcel>}, \texttt{<ecel>}), continuations from the left, above, or both (\texttt{<lcel>}, \texttt{<ucel>}, \texttt{<xcel>}), and row boundaries (\texttt{<nl>}). Explicit markers preserve grid positions even when cells are empty or merged. The income statement in Figure~\ref{fig:otsl7-comparison} requires 136 tokens in HTML and 62 in OTSL7, a 54.4\% reduction with all cell values and header spans preserved.

Warmup uses verified full-page transcriptions for standard autoregressive cross-entropy training. It adapts the model to the joint Markdown--OTSL7 output space while teaching content recognition, table structure, and reading order. Cell text and structural markers are learned in the same sequence, coupling recognition with the placement of cells and their spans. The Parser--Critic loop supplies verified corrections as additional supervision for full-page content and structure. Non-document images without text receive empty targets to constrain generation when no textual evidence is present. Section~\ref{sec:critic} details verification and the return of corrected hard cases to training.

UL Refinement then targets erroneous loops during long-sequence generation. Full-page parsing may repeatedly emit text lines, table rows, or empty cells until the length limit is reached, omitting subsequent content. Financial documents also contain legitimate repetition, including repeated amounts, item names, and regularly arranged empty cells. Training must therefore distinguish repetition in the source from erroneous continuation during generation. We combine cross-entropy supervision on correct transcriptions with an unlikelihood penalty~\cite{welleck2019unlikelihood} on erroneous trajectories:
\begin{equation}
\mathcal{L}_{\mathrm{refine}}
  =\mathcal{L}_{\mathrm{clean}}
    +\lambda_{\mathrm{UL}}\mathcal{L}_{\mathrm{UL}},
\label{eq:refinement-objective}
\end{equation}
\begin{equation}
\mathcal{L}_{\mathrm{UL}}
  =-\frac{1}{|M|}\sum_{t\in M}
    \log\left(1-p_{\theta}(z_t\mid x,q,z_{<t})\right).
\label{eq:unlikelihood}
\end{equation}
Here, $\mathcal{L}_{\mathrm{clean}}$ is the cross-entropy loss on correct transcriptions, $z$ is a collected erroneous generation trajectory, $M$ contains token positions marked as abnormal repetition, and $\lambda_{\mathrm{UL}}$ controls the penalty weight. The penalty applies only at marked positions, reducing the probability of continuing an erroneous loop in the corresponding context. The clean-transcription branch preserves supervision on legitimate repetition, jointly optimizing loop suppression and faithful transcription.

RLVR subsequently extends the objective from token-level fitting to the joint quality of full-page content and structure. Given a candidate parse $\hat y$ and a reference transcription $y^{*}$, we segment and align their text, formula, and table blocks to obtain a set of aligned block pairs $\mathcal{P}$. The task reward combines content fidelity and reading order:
\begin{equation}
r_{\mathrm{task}}=0.8\,r_{\mathrm{content}}+0.2\,r_{\mathrm{order}}.
\label{eq:task-reward}
\end{equation}
For each aligned pair $(s,s^{*})\in\mathcal{P}$, the content score depends on the reference block type. Text and formulas use normalized edit similarity. Tables undergo structural validity checks before decoding and TEDS evaluation; invalid tables receive zero:
\begin{equation}
m(s,s^{*})=
\begin{cases}
1-\mathrm{EditDist}(s,s^{*}), & s^{*}\text{ is text or a formula},\\[3pt]
\mathrm{TEDS}(D(s),D(s^{*})), & s^{*}\text{ is a table and }s\text{ is valid},\\[3pt]
0, & s^{*}\text{ is a table and }s\text{ is invalid}.
\end{cases}
\label{eq:block-reward}
\end{equation}
Here, $\mathrm{EditDist}(\cdot,\cdot)\in[0,1]$ is normalized Levenshtein distance, $D(\cdot)$ denotes OTSL7 decoding, and TEDS evaluates both cell content and merge structure. Let $\mathcal{S}^{*}$ contain all reference blocks, with positive weights $w_{s^{*}}$. The full-page content reward is
\begin{equation}
r_{\mathrm{content}}(\hat y,y^{*})=
\frac{\sum_{(s,s^{*})\in\mathcal{P}} w_{s^{*}}\,m(s,s^{*})}
     {\sum_{s^{*}\in\mathcal{S}^{*}} w_{s^{*}}}.
\label{eq:content-reward}
\end{equation}
The denominator includes all reference blocks, whereas unmatched reference blocks contribute nothing to the numerator, so omitted content lowers the full-page reward. Setting all weights to one yields uniform aggregation over reference blocks. Let $\hat o$ and $o^{*}$ denote the linearized predicted and reference block orders after alignment. The reading-order reward is
\begin{equation}
r_{\mathrm{order}}(\hat y,y^{*})
  =1-\mathrm{EditDist}(\hat o,o^{*}).
\label{eq:order-reward}
\end{equation}
This block-sequence similarity complements content fidelity, encouraging accurate content, complete structure, and coherent reading order. Together, validity checks constrain whether a table can be decoded, TEDS assesses its cell content and merge structure, the full-page content reward penalizes omissions, and the order reward evaluates block arrangement. Structural fidelity is thus addressed through both the output representation and the training objective.

We optimize the Parser using Group Relative Policy Optimization (GRPO)~\cite{shao2024deepseekmath}. For each input $(x,q)$, we sample $G=4$ parses $\hat y_i$ from the rollout policy $\pi_{\mathrm{old}}$ and compute $R_i=r_{\mathrm{task}}(\hat y_i,y^*)$ using Eq.~\eqref{eq:task-reward}. Let $\mu_R=G^{-1}\sum_{j=1}^G R_j$ and $\sigma_R^2=G^{-1}\sum_{j=1}^G(R_j-\mu_R)^2$ denote the group mean and variance. For a small constant $\varepsilon>0$, all tokens in $\hat y_i$ share the advantage
\begin{equation}
\hat A_i=\frac{R_i-\mu_R}{\sigma_R+\varepsilon}.
\label{eq:grpo-advantage}
\end{equation}

For the token at position $t$, the importance sampling ratio between the current policy $\pi_\theta$ and the rollout policy $\pi_{\mathrm{old}}$ is
\begin{equation}
\rho_{i,t}(\theta)=
\frac{\pi_\theta(\hat y_{i,t}\mid x,q,\hat y_{i,<t})}
     {\pi_{\mathrm{old}}(\hat y_{i,t}\mid x,q,\hat y_{i,<t})}.
\label{eq:grpo-ratio}
\end{equation}
With a clipping threshold of $\epsilon_{\mathrm{clip}}=0.2$, the surrogate objective for each token is
\begin{equation}
J_{i,t}(\theta)=\min\!\left\{
  \rho_{i,t}(\theta)\hat A_i,\,
  \operatorname{clip}\!\left(\rho_{i,t}(\theta),1-\epsilon_{\mathrm{clip}},1+\epsilon_{\mathrm{clip}}\right)\hat A_i
\right\}.
\label{eq:grpo-surrogate}
\end{equation}

Following DAPO~\cite{yu2025dapo}, we average $J_{i,t}$ over all response tokens in a valid group. This gives each token equal weight across parses of different lengths. With $T_i=|\hat y_i|$, the training loss is
\begin{equation}
\mathcal{L}_{\mathrm{GRPO}}(\theta)=
-\mathbb{E}\!\left[
  \frac{\sum_{i=1}^{G}\sum_{t=1}^{T_i}J_{i,t}(\theta)}
       {\sum_{i=1}^{G}T_i}
\right]
+\lambda_{\mathrm{KL}}\,D_{\mathrm{KL}}\!\left(\pi_\theta\parallel\pi_{\mathrm{ref}}\right).
\label{eq:grpo-loss}
\end{equation}
The expectation is over inputs and the valid groups sampled for each input. We initialize $\pi_\theta$ from the UL-refined checkpoint and keep a frozen copy as the reference policy $\pi_{\mathrm{ref}}$. The coefficient $\lambda_{\mathrm{KL}}$ controls the strength of the KL penalty. DAPO's dynamic sampling discards a group if its rewards have zero variance, any response is truncated, or block alignment times out. We sample fresh groups until each on-policy update has 32 valid groups (128 trajectories).

These stages first establish full-page transcription, then reduce looping and truncation, and finally optimize content, tables, and reading order through full-page rewards. Checkpoint selection considers parsing quality, abnormal repetition rate, page completion, and behavior on images without text, assessing both recognition and generation stability.

\subsection{The Critic: Multi-Agent Verification and Skill Refinement}
\label{sec:critic}

\begin{figure}[!t]
  \centering
  \includegraphics[width=\linewidth]{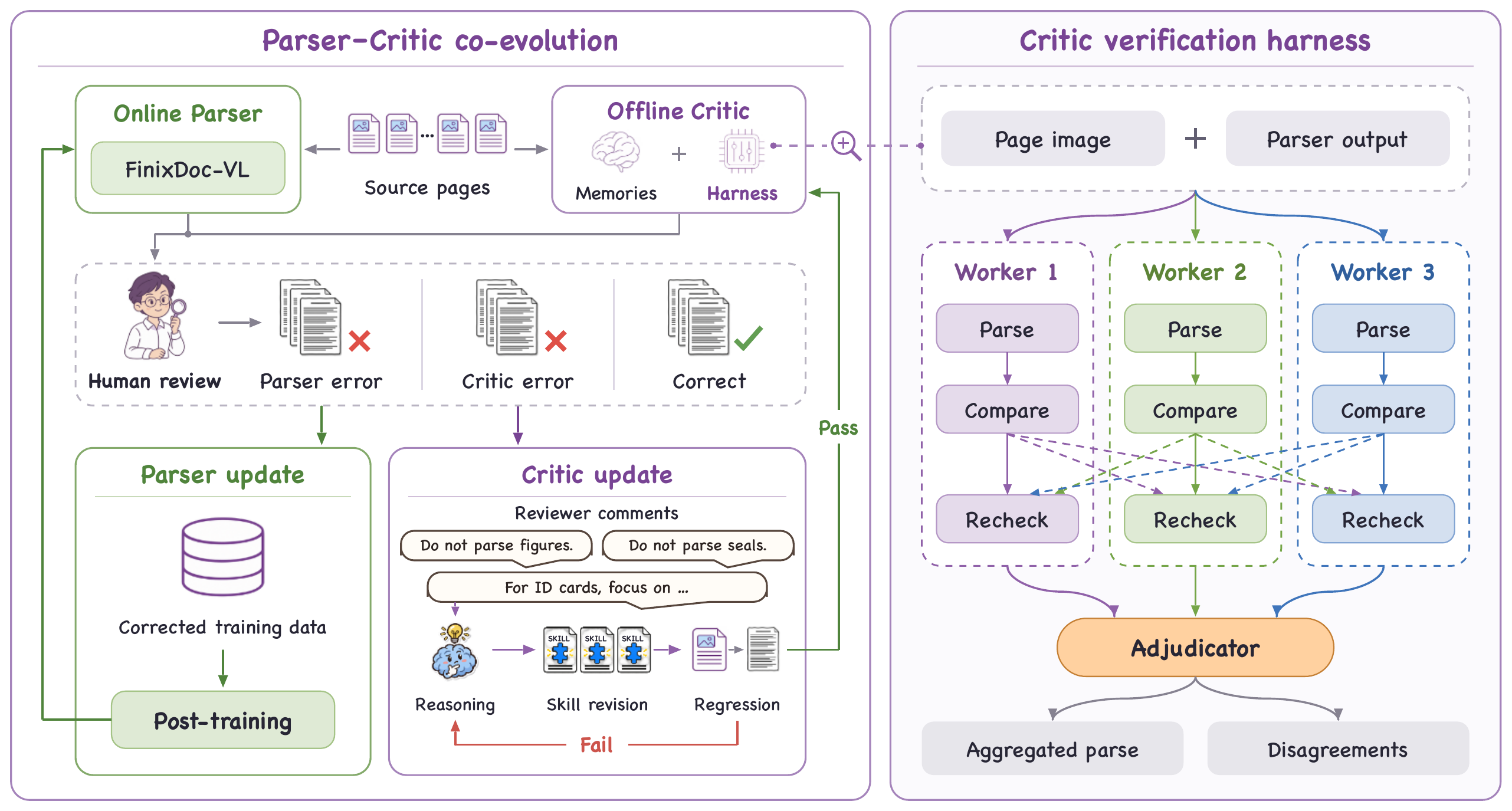}
  \caption{\textbf{Parser--Critic co-evolution and verification.}
    The left panel shows how human review guides Parser training and Critic skill revision. The right panel expands the verification harness. Dashed arrows trace each Worker's output from \emph{Compare} to the other two Workers at \emph{Recheck}.}
  \label{fig:critic-overview}
\end{figure}

The offline Critic combines a verification harness $H$ with a library of annotation skills $S_t$ (Figure~\ref{fig:critic-overview}). The harness coordinates three general-purpose agents, called Workers, and an Adjudicator. The library serves as the Critic's memory across rounds of verification. Human feedback informs revisions to the skills while the base model parameters $\phi$ remain fixed. At round $t$, the Critic takes a page image $x$ and the Parser output $y_t^P$ and returns an aggregated parse $y_t^C$ and a set of localized disagreements $\Delta_t$.
\begin{equation}
(y_t^C,\Delta_t)=C_{\phi,H,S_t}(x,y_t^P),
\label{eq:critic}
\end{equation}
\begin{equation}
\Delta_t=\mathrm{Diff}_{S_t}(y_t^P,y_t^C).
\label{eq:critic-disagreement}
\end{equation}
The comparison $\mathrm{Diff}_{S_t}$ treats two readings as equivalent if they agree in content and structure under the current annotation rules. It identifies differences in text, formulas, table structure, and reading order, including content omitted from either parse.

The right panel of Figure~\ref{fig:critic-overview} shows how the harness controls which outputs each Worker can inspect. All three Workers parse the entire page, but they focus on different sources of error. Worker~1 pays particular attention to text in low-quality regions, Worker~2 checks table entries and cells spanning multiple rows or columns, and Worker~3 looks for omissions near page margins and corners.

Each Worker first transcribes the page independently using only the image and the applicable skills (\emph{Parse}). The harness then reveals the Parser output (\emph{Compare}). Wherever the two readings differ, the Worker re-examines the disputed glyphs and their context in the source image. Once all three Workers complete this comparison, the harness freezes their results. Each Worker then checks its reading against the other two (\emph{Recheck}). The shared snapshot ensures that revisions by one Worker cannot change what the others inspect.

Workers can spend additional computation on a disputed region by repeatedly cropping and magnifying it or by asking a model to choose between candidate readings and report its confidence. Low confidence alone does not establish that the image is blurred. Workers distinguish an unreadable region from a confirmed blank to avoid silently dropping content.

The Adjudicator aligns the final readings by region. If at least two Workers agree under the annotation rules, it adopts their reading. Otherwise, it re-examines the image and the competing interpretations. The resulting full-page parse is compared with the Parser output to locate the disagreements in $\Delta_t$.

Cross-checking can propagate an error across Workers. Human reviewers therefore prioritize the regions in $\Delta_t$ and check both parses against the source image and annotation rules. As the left panel of Figure~\ref{fig:critic-overview} illustrates, reviewers correct Parser errors for use in post-training and document Critic errors to guide skill revision. A single page can contribute to both updates.

For each Critic error, reviewers record the expected reading, the applicable rule, and any missed exception in $\mathcal{F}_t$. Their comments may clarify whether to transcribe seals or how to represent merged cells. The Skill Refiner identifies missing, ambiguous, or overly broad rules and cases where Workers failed to follow existing guidance. It then proposes $S'_t=R(S_t,\mathcal{F}_t)$. Skills are organized by document type or parsing problem. Workers read summaries first and load detailed procedures, exceptions, and positive and negative visual examples only as needed.

We evaluate each proposed revision with the full harness on a regression set $\mathcal{R}_t$ of representative documents and previously adjudicated errors. Acceptance requires that the revision correct the target error while preserving previously correct behavior.
\begin{equation}
S_{t+1}=\begin{cases}
S'_t, & \mathrm{Accept}(C_{\phi,H,S'_t},C_{\phi,H,S_t},\mathcal{R}_t)=1,\\[3pt]
S_t, & \text{otherwise}.
\end{cases}
\label{eq:skill-update}
\end{equation}
Testing the full harness also reveals whether a revision interferes with skill retrieval, conflicts with other rules, or changes how Workers and the Adjudicator resolve disagreements. If a revision fails, the active library remains unchanged and the Skill Refiner receives the failed cases for another round. Newly adjudicated errors expand the regression set for subsequent rounds.

\subsection{Inference Acceleration through Speculative Decoding}
\label{sec:speculative-decoding}

Dense tables and full-page Markdown often produce long output sequences, making token-by-token autoregressive decoding expensive in serial execution. We adopt DFlash2~\cite{inco2026dflash2} and train a lightweight block-parallel drafting module for the target Parser. A conventional standalone small-model drafter predicts subsequent tokens sequentially from a token prefix. DFlash2 instead conditions on the target model's contextual hidden states, shares its token embeddings and output head, and uses block diffusion to predict masked positions in parallel within a single forward pass. It thus reuses context representations already computed by the Parser. DFlash2 further introduces local convolution to improve predictions toward the end of a candidate block, and a lightweight path selector to construct coherent sequences from per-position candidate sets. The target Parser then verifies candidates in parallel, accepts the verified contiguous prefix, and continues generation. This design reduces serial work in both drafting and target decoding, with final outputs determined by target-Parser verification.

Building on this design, we draw on the RSI-based system optimization approach of SpecPilot~\cite{li2026specpilot} to iteratively optimize DFlash2 for FinixDoc-VL's long-sequence parsing workload. Agents use performance measurements to locate bottlenecks in drafting, verification, and execution scheduling, propose and implement changes, and validate output correctness and realized speedups through a common harness. Validated changes become the starting point for the next iteration. Effective mechanisms and their validation records accumulate as reusable experience, progressively adapting optimization to the particular combination of parsing model, hardware, and serving workload.

Inference gains depend on both the number of accepted tokens per iteration and the execution cost of drafting and verification. We therefore jointly examine acceptance rate, average decoding speed, and total batch processing time. In a controlled comparison using a fixed Parser checkpoint on one H20 GPU with batch size~1, DFlash2 increases average decoding speed after the first token from 632 to 2,240 tokens/s, a $3.54\times$ speedup over standard autoregressive decoding. Total generation time for the evaluation workload decreases from 1,444 to 605 seconds, a $2.39\times$ speedup measured over the generation window.

\subsection{Metrics and Comparison Settings}
\label{sec:vl-evaluation}

We evaluate FinixDoc-VL in terms of parsing quality, generation stability, and inference efficiency. The specialized-parser comparisons in the three tables below use the same frozen evaluation batch, covering FinixDoc-VL-2.0 and ten external parsing models. Table~\ref{tab:vl-quality} additionally includes five API-hosted general-purpose models evaluated at $C=1$ on the same 1,257-page benchmark (500 Digital, 300 Photo, and 457 Inner pages). We use FinixDocBench and its Digital, Photo, and Inner subsets, described in the original report~\cite{wang2026finixdoc}. The locally deployed parsing models run on a single NVIDIA H20 with request concurrency $C=1$, sharing input images, reference annotations, and scoring code, while using official or previously frozen inference recipes. Predictions undergo only content-preserving presentation normalization; body text and table structure are retained.

\subsubsection{Parsing Quality}

Text and reading order are evaluated using normalized edit distance (NED) and reported as similarity scores, $100(1-\mathrm{NED})$. Table TEDS evaluates both cell content and structure, while TEDS-S evaluates table structure alone, following the metric terminology used in recent document parsing reports~\cite{niu2025mineru25,cui2026paddleocrvl18}. All metrics are scaled to 0--100. Overall, text, table TEDS, and reading-order scores in Table~\ref{tab:vl-quality} follow the Public protocol of the public FinixDocBench scoring script, which assigns zero to missing tables. TEDS-S is supplementary and does not enter the overall score. For the five additional general-purpose models, TEDS-S uses the full-benchmark aggregate reported in the evaluation. Let subset $k$ contain $N_k$ pages, with $N=\sum_k N_k$. Subset and overall scores are
\begin{equation}
S_k=\frac{S_{\mathrm{text}}^{(k)}+S_{\mathrm{table}}^{(k)}+S_{\mathrm{order}}^{(k)}}{3},
\label{eq:subset-score}
\end{equation}
\begin{equation}
S_{\mathrm{overall}}=\sum_k\frac{N_k}{N}S_k.
\label{eq:benchmark-aggregation}
\end{equation}

\begin{table}[!htbp]
\centering
\captionsetup{width=0.88\textwidth}
\caption{\textbf{Parsing quality on FinixDocBench.} Overall scores use the Public protocol; TEDS-S is supplementary. All values are on a 0--100 scale; higher is better. Text and reading order report \mbox{$100(1-\mathrm{NED})$}.}
\label{tab:vl-quality}
\small
\setlength{\tabcolsep}{5pt}
\begin{tabularx}{0.88\textwidth}{Xrrrrr}
\toprule
Model & Overall & Text & \multicolumn{2}{c}{Table} & Reading Order \\
\cmidrule(lr){4-5}
 & Score $\uparrow$ & $1-\mathrm{NED}\uparrow$ & TEDS $\uparrow$ & TEDS-S $\uparrow$ & $1-\mathrm{NED}\uparrow$ \\
\midrule
\rowcolor{black!4}[0pt][0pt]
\multicolumn{6}{@{}l@{}}{\strut\hspace{4pt}\textcolor{black!65}{\textit{Specialized OCR and document-parsing models}}} \\
OXR-1.0 & 63.07 & 69.29 & 59.90 & 77.79 & 60.02 \\
DeepSeek-OCR-2 & 63.48 & 73.51 & 52.50 & 72.62 & 64.43 \\
GLM-OCR & 65.82 & 72.47 & 63.72 & 76.93 & 61.26 \\
dots.mocr & 66.98 & 78.94 & 51.00 & 80.87 & 70.99 \\
Xiaomi-OCR-0 & 67.48 & 72.51 & 68.45 & 79.44 & 61.49 \\
PaddleOCR-VL-1.8 & 67.91 & 73.62 & 65.98 & 75.79 & 64.11 \\
TeleOCR & 68.56 & 74.56 & 63.17 & 77.89 & 67.96 \\
HunyuanOCR-1.5 & 71.68 & 79.61 & 64.41 & 79.02 & 71.00 \\
MinerU2.5-Pro (std) & 72.82 & 77.48 & 67.29 & 79.94 & 73.68 \\
OvisOCR3 & 78.02 & 83.88 & 69.92 & 81.71 & 80.26 \\
\midrule
\rowcolor{black!4}[0pt][0pt]
\multicolumn{6}{@{}l@{}}{\strut\hspace{4pt}\textcolor{black!65}{\textit{General-purpose multimodal models}}} \\
Qwen4-35B-A3B & 74.16 & 82.17 & 58.24 & 83.37 & 82.06 \\
DeepSeek-V4.1-Flash & 79.10 & 83.31 & 67.40 & 86.40 & 86.60 \\
Kimi-K3.1-Pro & 80.28 & 85.16 & 74.82 & \textbf{87.80} & 80.87 \\
Hy4-flash & 80.71 & 86.22 & 72.76 & 84.74 & 83.15 \\
GLM-5.3-Flash & 81.82 & 86.28 & 74.59 & 87.23 & 84.59 \\
\midrule
\rowcolor{black!4}[0pt][0pt]
\multicolumn{6}{@{}l@{}}{\strut\hspace{4pt}\textcolor{black!65}{\textit{FinixDoc series}}} \\
FinixDoc-VL-1.0~\cite{wang2026finixdoc} & 81.43 & 84.23 & 71.56 & 84.17 & 88.50 \\
\rowcolor{blue!8}
\textbf{FinixDoc-VL-2.0} & \textbf{86.57} & \textbf{92.60} & \textbf{76.04} & 87.72 & \textbf{91.05} \\
\bottomrule
\end{tabularx}
\end{table}

FinixDoc-VL-2.0 achieves 86.57 overall, exceeding the strongest general-purpose baseline, GLM-5.3-Flash, by 4.75 points and the strongest specialized baseline, OvisOCR3, by 8.55 points. It leads in text, table TEDS, and reading order, while Kimi-K3.1-Pro achieves the highest TEDS-S score at 87.80, slightly above FinixDoc-VL-2.0 at 87.72. These results indicate strong overall parsing quality while leaving room to improve table structure reconstruction. For detailed comparisons on FinixDigital, FinixPhoto, and FinixInner, including additional baselines, see Appendix~\ref{app:parsing-results}.

To complement the aggregate comparison, Appendix~\ref{app:qualitative-comparisons} presents actual parsing outputs with the key differences highlighted. Figures~\ref{fig:qualitative-v1-alignment} and~\ref{fig:qualitative-v1-payment} compare FinixDoc 2.0 with FinixDoc 1.0 on camera-captured receipts, illustrating improved quantity--unit--amount associations and payment transcription. Comparisons with specialized parsers and general-purpose models in Figures~\ref{fig:qualitative-benefit-table}--\ref{fig:qualitative-stamp-occlusion} show column misalignment, altered clause identifiers, and fee-name recognition errors in selected baseline outputs, alongside FinixDoc 2.0's corresponding parses.

\subsubsection{Generation Stability}

Generation stability covers visible content loops and repetition that reaches the output length limit. The cross-model report detects loops using the visible-content LF30$\times$20 rule. Repeat-to-Max (R2M) requires both reaching the length limit and evidence of repetition. The two metrics are counted separately according to their respective trigger conditions (Table~\ref{tab:vl-stability}). For their distribution across the three document subsets, see Appendix~\ref{app:subset-stability}.

\begin{table}[!htbp]
\centering
\captionsetup{width=0.88\textwidth}
\caption{\textbf{Generation stability on FinixDocBench.} Lower is better.}
\label{tab:vl-stability}
\small
\setlength{\tabcolsep}{5pt}
\begin{tabularx}{0.88\textwidth}{p{0.34\textwidth}*{4}{>{\centering\arraybackslash}X}}
\toprule
Model & \multicolumn{2}{c}{Loop $\downarrow$} & \multicolumn{2}{c}{R2M $\downarrow$} \\
\cmidrule(lr){2-3}\cmidrule(lr){4-5}
 & Pages & Rate (\%) & Pages & Rate (\%) \\
\midrule
\rowcolor{black!4}[0pt][0pt]
\multicolumn{5}{@{}l@{}}{\strut\hspace{4pt}\textcolor{black!65}{\textit{Specialized OCR and document-parsing models}}} \\
TeleOCR & 34 & 2.71 & 3 & 0.24 \\
DeepSeek-OCR-2 & 29 & 2.31 & 27 & 2.15 \\
PaddleOCR-VL-1.8 & 12 & 0.95 & 15 & 1.19 \\
OXR-1.0 & 7 & 0.56 & 7 & 0.56 \\
GLM-OCR & 7 & 0.56 & 1 & 0.08 \\
MinerU2.5-Pro (std) & 6 & 0.48 & 1 & 0.08 \\
Xiaomi-OCR-0 & 1 & 0.08 & \textbf{0} & \textbf{0.00} \\
OvisOCR3 & \textbf{0} & \textbf{0.00} & 5 & 0.40 \\
dots.mocr & \textbf{0} & \textbf{0.00} & 4 & 0.32 \\
HunyuanOCR-1.5 & \textbf{0} & \textbf{0.00} & \textbf{0} & \textbf{0.00} \\
\midrule
\rowcolor{black!4}[0pt][0pt]
\multicolumn{5}{@{}l@{}}{\strut\hspace{4pt}\textcolor{black!65}{\textit{General-purpose multimodal models}}} \\
GLM-5.3-Flash & 7 & 0.56 & \textbf{0} & \textbf{0.00} \\
Qwen4-35B-A3B & 3 & 0.24 & \textbf{0} & \textbf{0.00} \\
Hy4-flash & 2 & 0.16 & 2 & 0.16 \\
DeepSeek-V4.1-Flash & 2 & 0.16 & 1 & 0.08 \\
Kimi-K3.1-Pro & 1 & 0.08 & 4 & 0.32 \\
\midrule
\rowcolor{blue!8}
\textbf{FinixDoc-VL-2.0} & 1 & 0.08 & \textbf{0} & \textbf{0.00} \\
\bottomrule
\end{tabularx}
\end{table}

FinixDoc-VL-2.0 exhibits one page with a content loop (0.08\%) and no R2M pages. Several selected baselines also achieve zero on one or both stability metrics. Loop counts must be interpreted alongside parsing quality: fewer loops alone do not establish that all source content has been preserved.

To quantify repetition below the loop-detection threshold, we also measure excess 4-gram repetition relative to the reference transcription, following Welleck et al.~\cite{welleck2019unlikelihood}. For a token sequence of length $T\geq4$,
\begin{equation}
\mathrm{rep}_4(y)=1-\frac{|\mathrm{uniq}_4(y)|}{T-3},
\label{eq:repetition-rate}
\end{equation}
\begin{equation}
\Delta\mathrm{rep}_4(\hat y,y^{*})
  =\max\{0,\mathrm{rep}_4(\hat y)-\mathrm{rep}_4(y^{*})\}.
\label{eq:excess-repetition}
\end{equation}
In the independent decoding comparison of Section~\ref{sec:speculative-decoding}, using a fixed UL checkpoint, standard decoding and DFlash2 both have a 95th-percentile excess repetition of 0.0407, three loop pages, and no R2M pages. This checkpoint differs from the release checkpoint above. The comparison tests whether changing decoding amplifies repetition and does not isolate the training benefit of UL.

\subsubsection{Inference Efficiency}

Cross-model efficiency comparisons report decoding throughput after the first token, end-to-end page throughput, and total processing time. End-to-end time includes time to first token (TTFT), decoding, and other processing overhead recorded by the evaluation workflow; decoding throughput measures only generation. Because output lengths and tokenizers differ, we report both pages/min and tokens/s. Table~\ref{tab:vl-efficiency} compares complete inference recipes, including full-page generation, region-wise serial pipelines, and official speculative decoding or multi-token prediction (MTP). Further details on latency percentiles and runtime components are provided in Appendix~\ref{app:inference-details}; the corresponding local inference configurations are listed in Appendix~\ref{app:inference-settings}.

\begin{table}[!htbp]
\centering
\caption{\textbf{Cross-model inference efficiency on one H20 at $C=1$.} Total time covers the full evaluation workload. Decoding speed and end-to-end page throughput have distinct timing boundaries.}
\label{tab:vl-efficiency}
\footnotesize
\setlength{\tabcolsep}{3pt}
\renewcommand{\arraystretch}{1.12}
\begin{tabularx}{\textwidth}{@{}p{0.24\textwidth}Xrrr@{}}
\toprule
Model & Inference recipe & \shortstack[r]{Decode\\(tokens/s)} & \shortstack[r]{End-to-end\\(pages/min)} & \shortstack[r]{Time\\(s)} \\
\midrule
\textbf{FinixDoc-VL-2.0} & SGLang + DFlash2 B16 & \textbf{3,758.39} & \textbf{95.47} & \textbf{790.02} \\
GLM-OCR & Region-wise serial + MTP-3 & 1,550.68 & 36.37 & 2,073.52 \\
HunyuanOCR-1.5 & vLLM + official DFlash and early stopping & 1,484.05 & 31.58 & 2,388.05 \\
DeepSeek-OCR-2 & vLLM, crop mode & 741.40 & 30.13 & 2,503.16 \\
PaddleOCR-VL-1.8 & Layout analysis + region-wise serial & 728.70 & 31.35 & 2,405.91 \\
OXR-1.0 & Layout analysis + region-wise serial & 668.90 & 21.24 & 3,550.67 \\
MinerU2.5-Pro (std) & Standard mode & 662.28 & 18.05 & 4,178.11 \\
OvisOCR3 & vLLM, standard AR & 569.40 & 21.45 & 3,515.45 \\
Xiaomi-OCR-0 & Layout analysis + region-wise serial & 509.66 & 16.42 & 4,592.83 \\
dots.mocr & vLLM, standard AR & 469.75 & 8.84 & 8,533.81 \\
TeleOCR & Transformers, region-wise serial AR & 45.57 & 1.97 & 38,338.00 \\
\bottomrule
\end{tabularx}
\end{table}

FinixDoc-VL-2.0 achieves 3,758.39 tokens/s in decoding throughput and 95.47 pages/min end to end, processing the full batch in 790.02 seconds. These are the best results in this comparison. The cross-system results reflect the joint effects of the model, output representation, inference engine, and acceleration configuration.

\FloatBarrier
To isolate DFlash2 acceleration, the controlled experiment in Section~\ref{sec:speculative-decoding} compares decoding methods with the same UL target checkpoint, one H20, batch size~1, and deterministic decoding. Average speed after the first token increases from 632 to 2,240 tokens/s ($3.54\times$), generation-window time decreases from 1,444 to 605 seconds ($2.39\times$), and draft acceptance is 82.8\%. The generation window excludes external I/O, preprocessing, and postprocessing; its timing boundary differs from the end-to-end measurements in Table~\ref{tab:vl-efficiency}. For the complete controlled decoding results, including parsing quality, repetition, and draft acceptance, see Appendix~\ref{app:controlled-decoding}.

\section{Agentic FinixDoc}
\label{sec:agentic-finixdoc}

\subsection{Overall Architecture}
\label{sec:agentic-overall}

Understanding financial documents requires accurate recognition followed by the integration of information distributed across body text, tables, and notes, verification of applicable conditions, and multi-step calculation. For ultra-long documents and oversized tables, a single model invocation is also constrained by image resolution and context budgets, making it difficult to retain both global information and local detail. Even with an accurate transcription, a single invocation over the complete text provides no iterative mechanism to revisit the source and collect additional evidence as questions arise during reasoning. These tasks therefore call for an execution process that interleaves reasoning with document access and keeps answer construction connected to source evidence.

\begin{figure}[!htbp]
  \centering
  \includegraphics[width=0.75\textwidth]{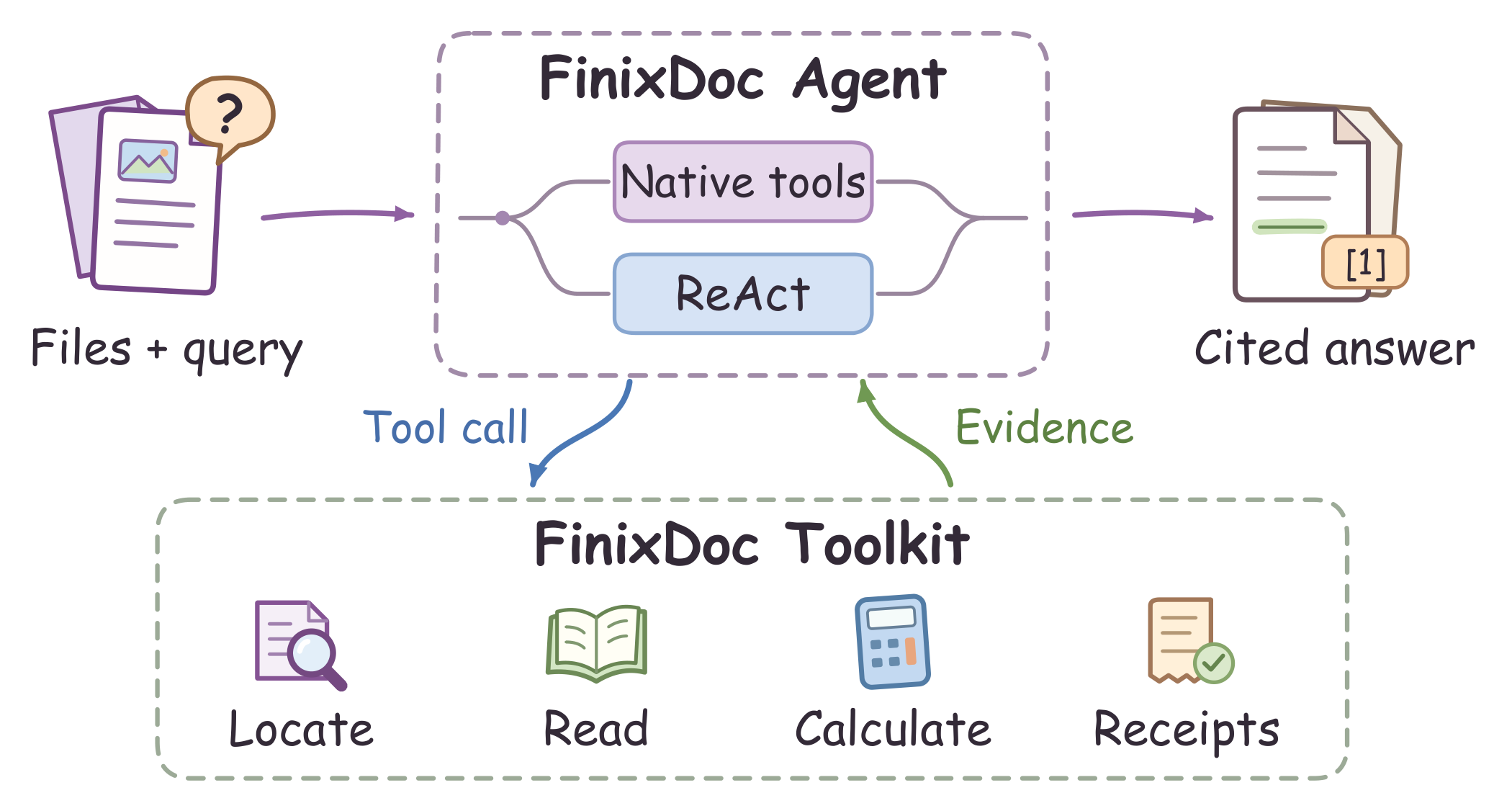}
  \caption{\textbf{Overall architecture of Agentic FinixDoc.} The Agent calls the Toolkit according to the input documents and question, uses returned evidence to continue solving the task, and produces an answer with source citations.}
  \label{fig:agentic-overall}
\end{figure}

We introduce Agentic FinixDoc, an execution framework, or harness, that builds on FinixDoc-VL's document perception capabilities and supports external general-purpose language models. As shown in Figure~\ref{fig:agentic-overall}, it comprises the FinixDoc Agent and FinixDoc Toolkit. The Agent uses an external model to interpret questions, select subsequent actions, and formulate answers. The Toolkit exposes reusable document localization, reading, and calculation capabilities through callable tools. This division lets the model acquire information incrementally while the framework records tool outputs and their provenance.

Given documents and a question, the Agent invokes the Toolkit through native tool calling or a ReAct-style loop~\cite{yao2023react}, using returned evidence to decide whether to search further, read additional regions, or calculate. As evidence accumulates, the Agent synthesizes an answer with citations pointing to the source document. Document perception, evidence acquisition, and reasoning thus form a single execution process that supports multi-step problem solving and source traceability. Section~\ref{sec:agentic-toolkit-agent} details the Toolkit and Agent mechanisms.

\subsection{Toolkit and Agent Design}
\label{sec:agentic-toolkit-agent}

FinixDoc Toolkit provides a unified interface for PDFs, images, long images, and tables. It has three layers: atomic tools perform individual operations such as cropping, OCR, retrieval, and arithmetic; general composite tools organize them into complete document actions such as localization and reading; and business tools package workflows such as receipt extraction and expense reconciliation. The Agent primarily calls composite tools and enables business tools as needed, separating perception operations, general document access, and business workflows. Tool specifications declare their purpose, inputs, outputs, applicability, and cost, while results carry data, evidence, errors, and execution records. Replaceable providers supply parsing and recognition, with FinixDoc-VL providing document perception independently of the tool interfaces. The Toolkit assigns document identifiers, inspects structure, and builds indexes on demand. For long or high-resolution images, it partitions regions using whitespace and horizontal table lines, favoring paragraph gaps and preserving detected table bands. Regions retain source-image coordinates and are transcribed by FinixDoc-VL into a searchable index; regions with failed transcriptions remain available for visual reading. Indexes and intermediate artifacts are reusable for subsequent operations on the same document. The \texttt{document.locate} tool retrieves candidates for multiple queries, fuses their rankings, and removes duplicates. Candidate snippets support navigation; \texttt{document.read} obtains citable content, with visual observation available for checking the source image. Each evidence record has a unique identifier and carries its document, page or region coordinates, and acquisition method. Localization narrows the search space, while reading establishes answer evidence. Numerical reasoning first obtains operands and their applicable conditions from the document, then calls \texttt{math.calculate}. Each variable carries a value, an evidence identifier, and a source quotation. The tool stores the expression, unit, result, and provenance as derived evidence. The model selects values and formulas; the tool performs deterministic arithmetic and preserves the path back to the source. Table~\ref{tab:agentic-tools} summarizes the main tool groups.

\begin{table}[!htbp]
  \centering
  \caption{\textbf{Main tool groups in FinixDoc Toolkit.} Actions are grouped by their common prefix.}
  \label{tab:agentic-tools}
  \small
  \setlength{\tabcolsep}{4pt}
  \renewcommand{\arraystretch}{1.16}
  \begin{tabularx}{\textwidth}{@{}lrX@{}}
    \toprule
    Tool prefix & Count & Actions \\
    \midrule
    \texttt{document.} & 9 &
      \texttt{open}, \texttt{inspect}, \texttt{parse}, \texttt{index},
      \texttt{search}, \texttt{locate}, \texttt{render}, \texttt{read},
      \texttt{observe} \\
    \texttt{long\_image.} & 3 &
      \texttt{index}, \texttt{search}, \texttt{read} \\
    \texttt{receipt.} & 4 &
      \texttt{extract}, \texttt{detect\_duplicates}, \texttt{reconcile},
      \texttt{export\_workbook} \\
    Other & 4 &
      \texttt{pdf.outline}, \texttt{table.query}, \texttt{math.calculate},
      \texttt{structured.apply\_patch} \\
    \bottomrule
  \end{tabularx}
\end{table}

\begin{figure}[!t]
  \centering
  \includegraphics[width=0.82\textwidth]{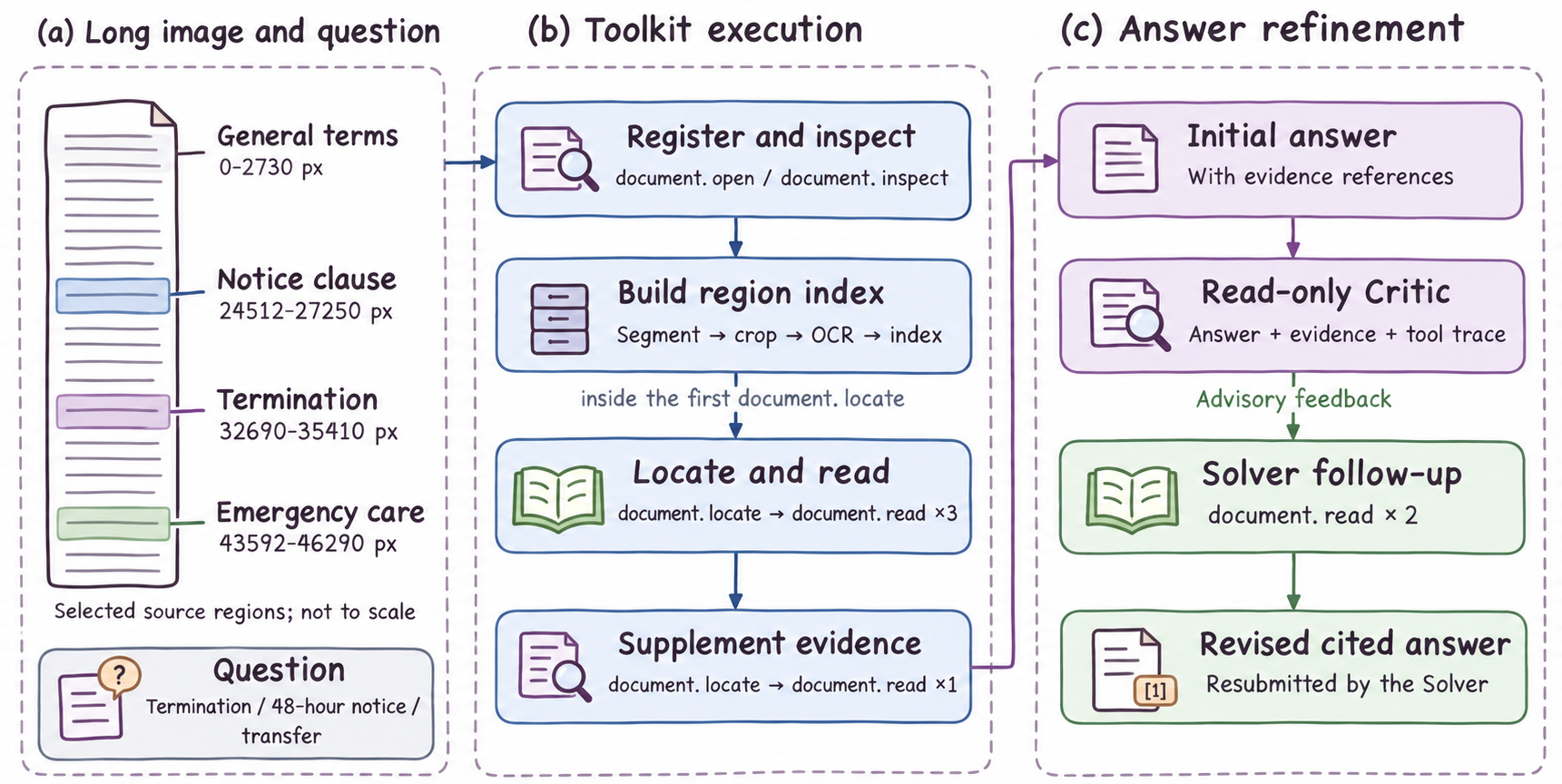}
  \caption{\textbf{Long-image execution trace.} The first localization call builds the index. Three initial reads and one further read precede two Solver reads after Critic review. Source coordinates come from the recorded trace; the document view is schematic.}
  \label{fig:agentic-long-image-trace}
  \vspace{-12pt} %
\end{figure}

\begin{figure}[!htbp]
  \centering
  \includegraphics[width=0.85\textwidth]{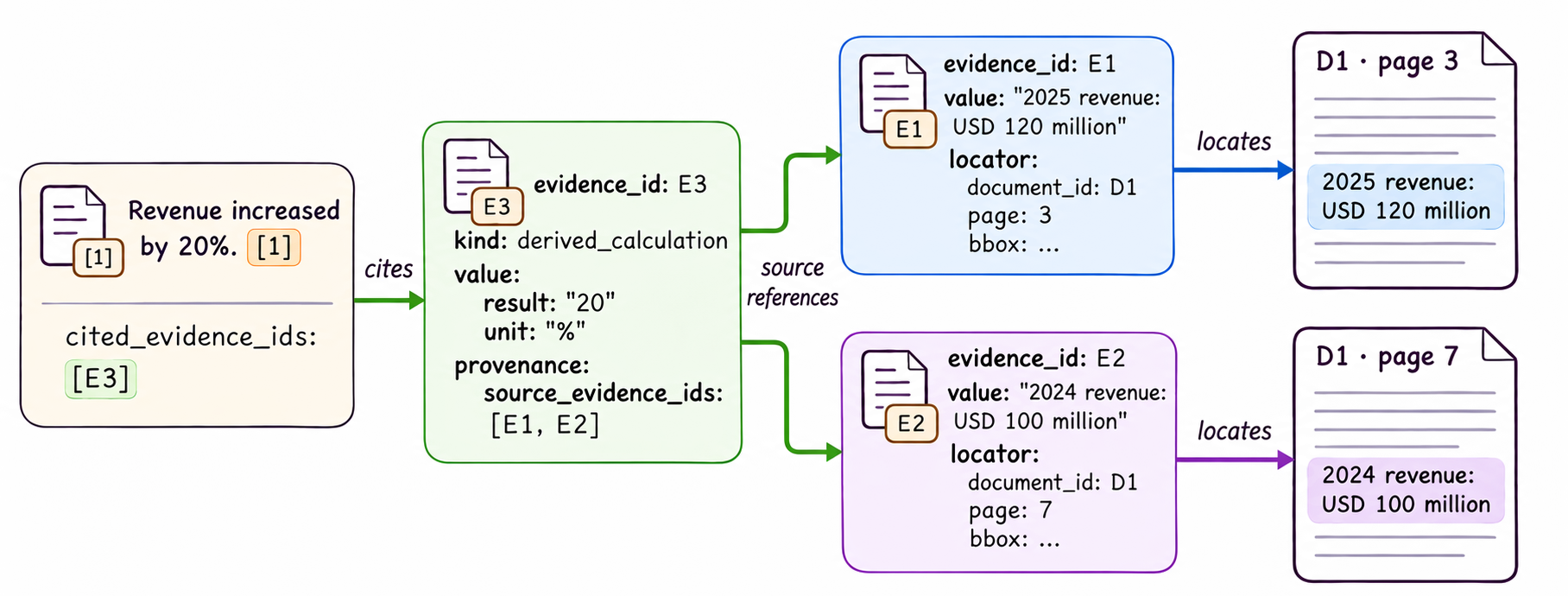}
  \caption{\textbf{Evidence records and source linkage.} Answer citations link through derived and source evidence to document regions. Arrows trace references, not execution order. Records are illustrative.}
  \label{fig:agentic-evidence-linkage}
\end{figure}

FinixDoc Agent uses an external general-purpose model to select searches, reads, calculations, and follow-up evidence gathering from the question, document structure, and tool specifications. The framework validates tool names and arguments, executes calls, and returns results; the execution path develops as evidence accumulates. Native tool calling is the default, with a ReAct backend supporting models without that interface. Observations, evidence, and artifacts enter a task-local workspace that retains previous queries, candidate locations, and reading records. When exceptions, ambiguous definitions, or missing variables arise, the Agent can gather further evidence and continue solving the task. Document facts come from tool evidence, while the model connects and interprets them. Execution is bounded by step, time, and call budgets, and tool results and timing are recorded. In the native backend, the model submits an answer and cited evidence identifiers through a dedicated interface, separately from evidence-gathering calls. The framework checks that the answer and citations are nonempty and that all cited evidence exists in the current workspace, expanding the provenance of derived evidence. Invalid submissions return to the model for correction. This validates citation references; semantic review is still needed to assess interpretation. Figure~\ref{fig:agentic-evidence-linkage} illustrates how an answer citation links to a derived evidence record, its source evidence, and the original document regions. After the first valid submission, the native backend invokes an advisory Critic by default to inspect the answer, evidence, and tool trace for material concerns and evidence gaps. Feedback returns to the original Solver with its full execution context. The Solver independently decides whether to follow up, revise, or retain its conclusion; the Critic does not rewrite the answer. Follow-up calls have an additional bounded budget. If no new valid submission is produced, the original answer is retained with a warning.

Figure~\ref{fig:agentic-long-image-trace} illustrates a complete execution on a long image of a transport accident insurance contract. Given the times of a cancellation request, an accident, emergency treatment, hospital transfer, and notification, the question asks whether the contract had terminated when the accident occurred, when a 48-hour notification period begins, whether notification after termination is late, and when transfer is required after stabilization. Answering requires cancellation provisions, notification provisions, and the definition of emergency care from different image regions. The framework first registers and inspects the image through \texttt{document.open} and \texttt{document.inspect}. The first \texttt{document.locate} call internally invokes \texttt{long\_image.index} for segmentation, cropping, transcription, and indexing, then fuses multi-query retrieval results. Three consecutive \texttt{document.read} calls obtain the three types of provisions, followed by one further localization and read. The Agent combines this evidence with the question's timeline to form an initial answer. In particular, cancellation takes effect at the later of the end of the day the insurer receives the request and the termination time specified in it; the emergency-care definition specifies the notification starting point and transfer requirements after stabilization. Following Critic review, the original Solver makes two additional reads, revises the answer, and resubmits it with citations, for six read calls overall. Evidence retains source coordinates: for example, the cancellation provision spans vertical pixels 32,690--35,410. The run also preserves 20 cropped image artifacts with SHA-256 hashes and crop coordinates, making localization, reading, and follow-up evidence gathering traceable to the inspected source regions.

\FloatBarrier

\subsection{Benchmark}
\label{sec:agentic-benchmark}

To evaluate evidence gathering across regions and multi-step reasoning in complex financial documents, we select 200 images from FinixDocBench and construct a benchmark of 400 questions. The long-image subset contains 200 questions based on 100 images of insurance contract terms; the oversized-table subset contains 200 questions based on 100 images of insurance cash-value tables. Questions cover clause interpretation, temporal reasoning, numerical calculation, table addressing, parameter binding, and unanswerable cases. Difficulty is designed along three dimensions: reasoning, information acquisition, and distractors. Detailed difficulty-construction criteria for the long-image and oversized-table subsets are provided in Appendix~\ref{app:benchmark-construction}, Tables~\ref{tab:appendix-long-image-difficulty} and~\ref{tab:appendix-table-difficulty}.

Kimi-K3 serves as both generator and judge during adversarial question generation. The generator uses human-annotated transcriptions to draft questions of a specified type and difficulty. FinixDoc Agent then answers each question from the source image in three independent runs. The judge checks the question and reference answer against the document and examines each response and its execution trace. A question enters the candidate pool if the agent fails on at least two of the three attempts. If all three answers are correct, the generator uses the judge's feedback to make the question harder for the next round.

Each candidate undergoes a final human review. Reviewers assess whether the question reflects a realistic task and verify the reference answer and supporting evidence against the source document. We retain a review record for each question and freeze the benchmark before evaluation.

\subsection{Results and Analysis}
\label{sec:agentic-results}

We compare FinixDoc Agent with three general-purpose agent harnesses on the 200-question long-image subset and the 150-question public FinanceBench sample. All four systems use GLM-5.3-Flash and the same FinixDoc Toolkit. Pi~\cite{pi2026harness} provides a minimal, extensible execution core adapted through extensions and skills. DeepAgents~\cite{langchain2026deepagents}, built on LangChain and LangGraph, supports planning, filesystem-based context management, and subagent delegation. DeepSeek Harness (DSH)~\cite{deepseek2026harness} uses a plugin architecture that decouples model adaptation, tool registration, session records, and the execution loop. FinixDoc Agent organizes evidence gathering, calculation, citation validation, and advisory review around document evidence.

\textbf{Answer accuracy} measures the fraction of questions answered correctly. \textbf{Evidence completeness} measures whether the necessary supporting evidence is provided and traceable to the source. \textbf{Joint pass rate}, our primary metric, requires both a correct answer and complete evidence for the same question. Each rate uses the total number of questions in the corresponding evaluation set as its denominator. Answers and evidence on the long-image subset are evaluated by GLM-5.3 using an LLM-as-Judge protocol. Runtime is reported as the mean, 95th percentile (P95), and maximum per-question duration, capturing average cost, high-latency tasks, and the slowest case, respectively.

\begin{table}[!htbp]
  \centering
  \caption{\textbf{Main results on the long-image subset.} All systems use GLM-5.3-Flash and FinixDoc Toolkit. Quality metrics report passing questions out of 200 and their percentages. Times are in seconds.}
  \label{tab:agentic-long-image-results}
  \footnotesize
  \setlength{\tabcolsep}{3pt}
  \renewcommand{\arraystretch}{1.15}
  \begin{tabular*}{\textwidth}{@{\extracolsep{\fill}}lcccccc@{}}
    \toprule
    System & Answer accuracy & Evidence completeness & Joint pass & Mean /s & P95 /s & Max /s \\
    \midrule
    DSH + Toolkit & 173/200 (86.5\%) & 174/200 (87.0\%) & 170/200 (85.0\%) & 142.6 & 301.6 & 478.1 \\
    DeepAgents + Toolkit & 174/200 (87.0\%) & 186/200 (93.0\%) & 166/200 (83.0\%) & 84.5 & \textbf{135.6} & 383.7 \\
    FinixDoc Agent & \textbf{183/200 (91.5\%)} & \textbf{190/200 (95.0\%)} & \textbf{180/200 (90.0\%)} & 81.9 & 241.2 & 991.7 \\
    Pi + Toolkit & 139/200 (69.5\%) & 151/200 (75.5\%) & 134/200 (67.0\%) & \textbf{70.9} & 152.5 & \textbf{348.5} \\
    \bottomrule
  \end{tabular*}
\end{table}

On the long-image subset, FinixDoc Agent achieves the highest answer accuracy, evidence completeness, and joint pass rate, jointly passing 90.0\% of questions (Table~\ref{tab:agentic-long-image-results}). Its 5.0-percentage-point lead over the strongest baseline indicates an advantage in producing correct answers with complete supporting evidence under the same model and Toolkit. Mean runtime is comparable to DeepAgents and 42.6\% lower than DSH. Pi remains faster on average; FinixDoc also has higher P95 and maximum runtimes than DeepAgents and Pi, leaving room to improve tail latency.

We further evaluate financial-report PDF question answering on the public FinanceBench sample~\cite{islam2023financebench}. The dataset supplies human-annotated answers, evidence text, and source-page references, providing a complementary assessment of financial information extraction and numerical reasoning.

\begin{table}[!htbp]
  \centering
  \caption{\textbf{Results on the public FinanceBench sample.} All systems use GLM-5.3-Flash and FinixDoc Toolkit. Quality metrics report passing questions out of 150 and their percentages, using the definitions in Table~\ref{tab:agentic-long-image-results}. Times are in seconds.}
  \label{tab:agentic-financebench-results}
  \footnotesize
  \setlength{\tabcolsep}{3pt}
  \renewcommand{\arraystretch}{1.15}
  \begin{tabular*}{\textwidth}{@{\extracolsep{\fill}}lcccccc@{}}
    \toprule
    System & Answer accuracy & Evidence completeness & Joint pass & Mean /s & P95 /s & Max /s \\
    \midrule
    FinixDoc Agent + Toolkit & \textbf{143/150 (95.33\%)} & \textbf{146/150 (97.33\%)} & \textbf{140/150 (93.33\%)} & 29.25 & 66.62 & 147.80 \\
    Pi + Toolkit & 142/150 (94.67\%) & 142/150 (94.67\%) & 138/150 (92.00\%) & \textbf{23.63} & \textbf{57.26} & 128.40 \\
    DSH + Toolkit & 140/150 (93.33\%) & 139/150 (92.67\%) & 136/150 (90.67\%) & 37.76 & 101.08 & 238.60 \\
    DeepAgents + Toolkit & 141/150 (94.00\%) & 144/150 (96.00\%) & 138/150 (92.00\%) & 31.80 & 74.50 & 176.20 \\
    \bottomrule
  \end{tabular*}
\end{table}

On FinanceBench, FinixDoc Agent again leads across the three quality metrics, with a joint pass rate of 93.33\% (Table~\ref{tab:agentic-financebench-results}). The 1.33-percentage-point margin over the strongest baseline is smaller than on the long-image subset, indicating a more modest quality advantage in this evaluation. Both mean and P95 runtime are lower than those of DSH and DeepAgents. Pi remains the fastest system, highlighting a tradeoff between the smaller quality gains and execution cost on this benchmark.

\section{Conclusion}
\label{sec:conclusion}

We presented FinixDoc 2.0, combining accurate financial document parsing with evidence-grounded understanding. FinixDoc-VL improves repetition suppression and full-page structural recovery through post-training, while DFlash2 reduces long-sequence generation cost. To obtain high-quality training data continuously, we developed an RSI workflow in which the Parser and Critic improve together. General-purpose agents repeatedly inspect source images under a harness and annotation skills: verified parsing errors become training examples, while verification errors guide skill revisions validated through regression checks. The central idea is to trade offline computation for annotation accuracy and accumulate reusable verification experience that feeds back into the model. FinixDoc-VL achieves an overall FinixDocBench score of 86.57, and DFlash2 provides a $3.54\times$ decoding speedup in a controlled comparison.

For document understanding, Agentic FinixDoc supplies a reusable Toolkit and execution harness for external general-purpose language models. It organizes localization, reading, calculation, and answer submission around evidence, retaining source locations and calculation provenance while supporting verification through citation validation and advisory review. We constructed a complex financial document benchmark with 400 questions over 200 images and evaluated the system on its long-image subset and public FinanceBench. With the same base model and Toolkit, FinixDoc Agent achieves the highest joint pass rate in both evaluations, supporting the value of organizing execution around document evidence. Future work will extend document and evaluation coverage and reduce tail latency in complex evidence-gathering tasks.

\FloatBarrier

\clearpage
\appendix
\makeatletter
\renewcommand{\@seccntformat}[1]{%
  \ifcsname appendixprefix@#1\endcsname
    \csname appendixprefix@#1\endcsname
  \fi
  \csname the#1\endcsname\quad}
\def\appendixprefix@section{Appendix\space}
\makeatother
\renewcommand{\thetable}{\thesection.\arabic{table}}
\renewcommand{\theHtable}{appendix.\thesection.\arabic{table}}
\section{Detailed Parsing Results}
\label{app:parsing-results}
\setcounter{table}{0}

Tables~\ref{tab:appendix-parsing-digital}--\ref{tab:appendix-parsing-inner} extend Table~\ref{tab:vl-quality} with additional specialized parsers and general-purpose models, reporting detailed results for each subset. Metrics and model groups follow the main comparison. FinixInner combines its two evaluation partitions using the same sample-weighted aggregation.
\begin{table}[!htbp]
\centering
\captionsetup{width=0.90\textwidth}
\caption{\textbf{Detailed parsing results on FinixDigital.} All scores are on a 0--100 scale; higher is better.}
\label{tab:appendix-parsing-digital}
\small
\setlength{\tabcolsep}{5pt}
\renewcommand{\arraystretch}{1.10}
\begin{tabularx}{0.90\textwidth}{Xrrrrr}
\toprule
Model & Overall & Text & \multicolumn{2}{c}{Table} & Reading Order \\
\cmidrule(lr){4-5}
 & Score $\uparrow$ & $1-\mathrm{NED}\uparrow$ & TEDS $\uparrow$ & TEDS-S $\uparrow$ & $1-\mathrm{NED}\uparrow$ \\
\midrule
\rowcolor{black!4}[0pt][0pt]
\multicolumn{6}{@{}l@{}}{\strut\hspace{4pt}\textcolor{black!65}{\textit{Specialized OCR and document-parsing models}}} \\
DeepSeek-OCR-2 & 79.53 & 85.76 & 80.35 & 93.80 & 72.49 \\
HunyuanOCR-1.5 & 80.31 & 87.20 & 82.22 & 89.28 & 71.52 \\
dots.mocr & 80.33 & 88.31 & 77.95 & 94.12 & 74.71 \\
PaddleOCR-VL-1.6 & 80.39 & 86.42 & 83.29 & 91.16 & 71.45 \\
GLM-OCR & 81.29 & 86.99 & 85.41 & 93.52 & 71.47 \\
Xiaomi-OCR-0 & 81.87 & 87.53 & 86.32 & 92.74 & 71.76 \\
PaddleOCR-VL-1.8 & 82.36 & 87.97 & 84.25 & 91.77 & 74.85 \\
OXR-1.0 & 82.39 & 88.64 & 84.96 & 94.56 & 73.58 \\
TeleOCR & 86.10 & 91.51 & 87.06 & 94.61 & 79.73 \\
MinerU2.5-Pro (adv) & 86.58 & 81.22 & 89.57 & 96.22 & 88.96 \\
OvisOCR3 & 92.16 & 96.57 & 86.72 & 93.75 & 93.19 \\
MinerU2.5-Pro (std) & 92.36 & 95.03 & 89.57 & \textbf{96.34} & 92.49 \\
\midrule
\rowcolor{black!4}[0pt][0pt]
\multicolumn{6}{@{}l@{}}{\strut\hspace{4pt}\textcolor{black!65}{\textit{General-purpose multimodal models}}} \\
Qwen3.5-0.8B (Base) & 50.00 & 71.85 & 2.41 & 78.09 & 75.75 \\
Qwen3.5-4B (Base) & 74.58 & 87.36 & 54.08 & 86.62 & 82.32 \\
MiniMax-M3 & 77.94 & 84.11 & 71.22 & 89.09 & 78.49 \\
Qwen3.8-27B & 85.22 & 91.62 & 79.65 & 89.83 & 84.40 \\
Kimi-K3-256K & 85.67 & 92.74 & 83.40 & 93.00 & 80.85 \\
Kimi-K3.1-Pro & 86.05 & 92.61 & 83.22 & 92.74 & 82.32 \\
Qwen4-35B-A3B & 86.42 & 92.16 & 80.33 & 91.75 & 86.78 \\
DeepSeek-V4.1-Flash & 86.46 & 92.22 & 79.44 & 90.43 & 87.70 \\
Hy4 & 87.83 & 92.35 & 84.15 & 92.29 & 86.99 \\
Hy4-flash & 88.85 & 94.15 & 83.28 & 91.13 & 89.11 \\
GLM-5.3-Flash & 88.98 & 93.28 & 86.13 & 93.45 & 87.52 \\
\midrule
\rowcolor{black!4}[0pt][0pt]
\multicolumn{6}{@{}l@{}}{\strut\hspace{4pt}\textcolor{black!65}{\textit{FinixDoc series}}} \\
FinixDoc-VL-1.0~\cite{wang2026finixdoc} & \textbf{93.19} & 96.10 & \textbf{92.07} & 93.67 & 91.40 \\
\rowcolor{blue!8}
\textbf{FinixDoc-VL-2.0} & 92.48 & \textbf{97.77} & 83.84 & 93.75 & \textbf{95.82} \\
\bottomrule
\end{tabularx}
\end{table}
\FloatBarrier

\clearpage
\begin{table}[!htbp]
\centering
\captionsetup{width=0.90\textwidth}
\caption{\textbf{Detailed parsing results on FinixPhoto.} All scores are on a 0--100 scale; higher is better.}
\label{tab:appendix-parsing-photo}
\small
\setlength{\tabcolsep}{5pt}
\renewcommand{\arraystretch}{1.10}
\begin{tabularx}{0.90\textwidth}{Xrrrrr}
\toprule
Model & Overall & Text & \multicolumn{2}{c}{Table} & Reading Order \\
\cmidrule(lr){4-5}
 & Score $\uparrow$ & $1-\mathrm{NED}\uparrow$ & TEDS $\uparrow$ & TEDS-S $\uparrow$ & $1-\mathrm{NED}\uparrow$ \\
\midrule
\rowcolor{black!4}[0pt][0pt]
\multicolumn{6}{@{}l@{}}{\strut\hspace{4pt}\textcolor{black!65}{\textit{Specialized OCR and document-parsing models}}} \\
OXR-1.0 & 37.35 & 45.38 & 30.29 & 57.22 & 36.38 \\
DeepSeek-OCR-2 & 38.32 & 54.52 & 15.92 & 42.99 & 44.52 \\
TeleOCR & 45.25 & 52.99 & 35.44 & 55.47 & 47.33 \\
PaddleOCR-VL-1.6 & 45.69 & 50.18 & 45.56 & 57.41 & 41.32 \\
GLM-OCR & 45.94 & 51.21 & 45.05 & 62.11 & 41.55 \\
PaddleOCR-VL-1.8 & 47.68 & 52.58 & 45.40 & 55.92 & 45.07 \\
MinerU2.5-Pro (std) & 48.62 & 56.28 & 43.22 & 59.84 & 46.35 \\
MinerU2.5-Pro (adv) & 48.93 & 56.30 & 43.54 & 59.93 & 46.96 \\
dots.mocr & 48.95 & 72.62 & 17.44 & 58.04 & 56.78 \\
Xiaomi-OCR-0 & 49.87 & 51.97 & 55.57 & 68.33 & 42.06 \\
OvisOCR3 & 52.65 & 61.02 & 46.77 & 61.06 & 50.15 \\
HunyuanOCR-1.5 & 59.21 & 69.87 & 43.47 & 66.08 & 64.29 \\
\midrule
\rowcolor{black!4}[0pt][0pt]
\multicolumn{6}{@{}l@{}}{\strut\hspace{4pt}\textcolor{black!65}{\textit{General-purpose multimodal models}}} \\
Qwen3.5-0.8B (Base) & 36.93 & 50.92 & 0.00 & 46.67 & 59.87 \\
Qwen3.5-4B (Base) & 46.21 & 60.66 & 14.42 & 73.48 & 63.55 \\
Qwen4-35B-A3B & 54.65 & 71.13 & 23.00 & 74.72 & 69.82 \\
MiniMax-M3 & 54.98 & 56.12 & 49.90 & 74.23 & 58.92 \\
Qwen3.8-27B & 61.36 & 73.13 & 37.80 & 84.37 & 73.15 \\
Hy4 & 63.22 & 66.60 & 58.00 & 73.02 & 65.04 \\
Hy4-flash & 67.03 & 71.13 & 64.23 & 80.50 & 65.73 \\
Kimi-K3.1-Pro & 68.81 & 72.25 & 64.97 & 79.68 & 69.21 \\
DeepSeek-V4.1-Flash & 69.30 & 73.69 & 58.53 & 84.36 & 75.68 \\
Kimi-K3-256K & 69.81 & 74.98 & 64.28 & 79.83 & 70.17 \\
GLM-5.3-Flash & 73.50 & 76.26 & \textbf{69.70} & \textbf{86.13} & 74.55 \\
\midrule
\rowcolor{black!4}[0pt][0pt]
\multicolumn{6}{@{}l@{}}{\strut\hspace{4pt}\textcolor{black!65}{\textit{FinixDoc series}}} \\
FinixDoc-VL-1.0~\cite{wang2026finixdoc} & 67.03 & 72.40 & 69.08 & 77.69 & 59.60 \\
\rowcolor{blue!8}
\textbf{FinixDoc-VL-2.0} & \textbf{76.37} & \textbf{82.05} & 66.87 & 81.87 & \textbf{80.18} \\
\bottomrule
\end{tabularx}
\end{table}
\FloatBarrier

\clearpage
\begin{table}[!htbp]
\centering
\captionsetup{width=0.90\textwidth}
\caption{\textbf{Detailed parsing results on FinixInner.} All scores are on a 0--100 scale; higher is better.}
\label{tab:appendix-parsing-inner}
\small
\setlength{\tabcolsep}{5pt}
\renewcommand{\arraystretch}{1.10}
\begin{tabularx}{0.90\textwidth}{Xrrrrr}
\toprule
Model & Overall & Text & \multicolumn{2}{c}{Table} & Reading Order \\
\cmidrule(lr){4-5}
 & Score $\uparrow$ & $1-\mathrm{NED}\uparrow$ & TEDS $\uparrow$ & TEDS-S $\uparrow$ & $1-\mathrm{NED}\uparrow$ \\
\midrule
\rowcolor{black!4}[0pt][0pt]
\multicolumn{6}{@{}l@{}}{\strut\hspace{4pt}\textcolor{black!65}{\textit{Specialized OCR and document-parsing models}}} \\
OXR-1.0 & 58.82 & 63.83 & 51.93 & 72.95 & 60.69 \\
GLM-OCR & 61.94 & 70.55 & 52.26 & 68.50 & 63.02 \\
DeepSeek-OCR-2 & 62.42 & 72.56 & 46.04 & 68.89 & 68.67 \\
PaddleOCR-VL-1.6 & 62.60 & 70.96 & 53.02 & 68.74 & 63.81 \\
Xiaomi-OCR-0 & 63.31 & 69.56 & 57.35 & 72.18 & 63.01 \\
dots.mocr & 64.21 & 72.84 & 43.54 & 81.37 & 76.25 \\
TeleOCR & 64.68 & 70.18 & 55.23 & 74.32 & 68.63 \\
PaddleOCR-VL-1.8 & 65.37 & 71.73 & 59.52 & 71.36 & 64.87 \\
MinerU2.5-Pro (adv) & 66.83 & 70.77 & 58.63 & 75.09 & 71.10 \\
MinerU2.5-Pro (std) & 67.32 & 72.21 & 58.72 & 75.19 & 71.03 \\
HunyuanOCR-1.5 & 70.40 & 77.71 & 58.66 & 76.28 & 74.84 \\
OvisOCR3 & 79.21 & 85.01 & 66.75 & 82.09 & 85.88 \\
\midrule
\rowcolor{black!4}[0pt][0pt]
\multicolumn{6}{@{}l@{}}{\strut\hspace{4pt}\textcolor{black!65}{\textit{General-purpose multimodal models}}} \\
Qwen3.5-0.8B (Base) & 45.28 & 53.07 & 4.73 & 65.63 & 78.05 \\
Qwen3.5-4B (Base) & 56.99 & 62.82 & 23.96 & 76.15 & 84.20 \\
MiniMax-M3 & 68.50 & 71.53 & 59.71 & 81.37 & 74.26 \\
Qwen4-35B-A3B & 73.55 & 78.49 & 57.20 & 79.88 & 84.95 \\
Qwen3.8-27B & 75.80 & 82.01 & 59.56 & 82.28 & 85.83 \\
DeepSeek-V4.1-Flash & 77.49 & 79.87 & 60.05 & 83.32 & 92.57 \\
Hy4 & 78.42 & 82.97 & 68.53 & 85.34 & 83.75 \\
GLM-5.3-Flash & 79.45 & 85.20 & 65.17 & 81.14 & 87.98 \\
Kimi-K3-256K & 79.71 & 85.54 & 69.37 & 86.98 & 84.23 \\
Hy4-flash & 80.80 & 87.46 & 66.86 & 80.53 & 88.07 \\
Kimi-K3.1-Pro & 81.50 & 85.48 & 72.09 & \textbf{87.73} & 86.93 \\
\midrule
\rowcolor{black!4}[0pt][0pt]
\multicolumn{6}{@{}l@{}}{\strut\hspace{4pt}\textcolor{black!65}{\textit{FinixDoc series}}} \\
FinixDoc-VL-1.0~\cite{wang2026finixdoc} & 84.08 & -- & -- & -- & -- \\
\rowcolor{blue!8}
\textbf{FinixDoc-VL-2.0} & \textbf{86.80} & \textbf{93.88} & \textbf{73.52} & 84.96 & \textbf{92.98} \\
\bottomrule
\end{tabularx}
\end{table}
\FloatBarrier

\clearpage
\section{Qualitative Parsing Comparisons}
\label{app:qualitative-comparisons}
\setcounter{figure}{0}
\renewcommand{\thefigure}{\thesection.\arabic{figure}}
\renewcommand{\theHfigure}{appendix.\thesection.\arabic{figure}}

\begin{figure}[!htbp]
  \centering
  \includegraphics[width=0.94\textwidth]{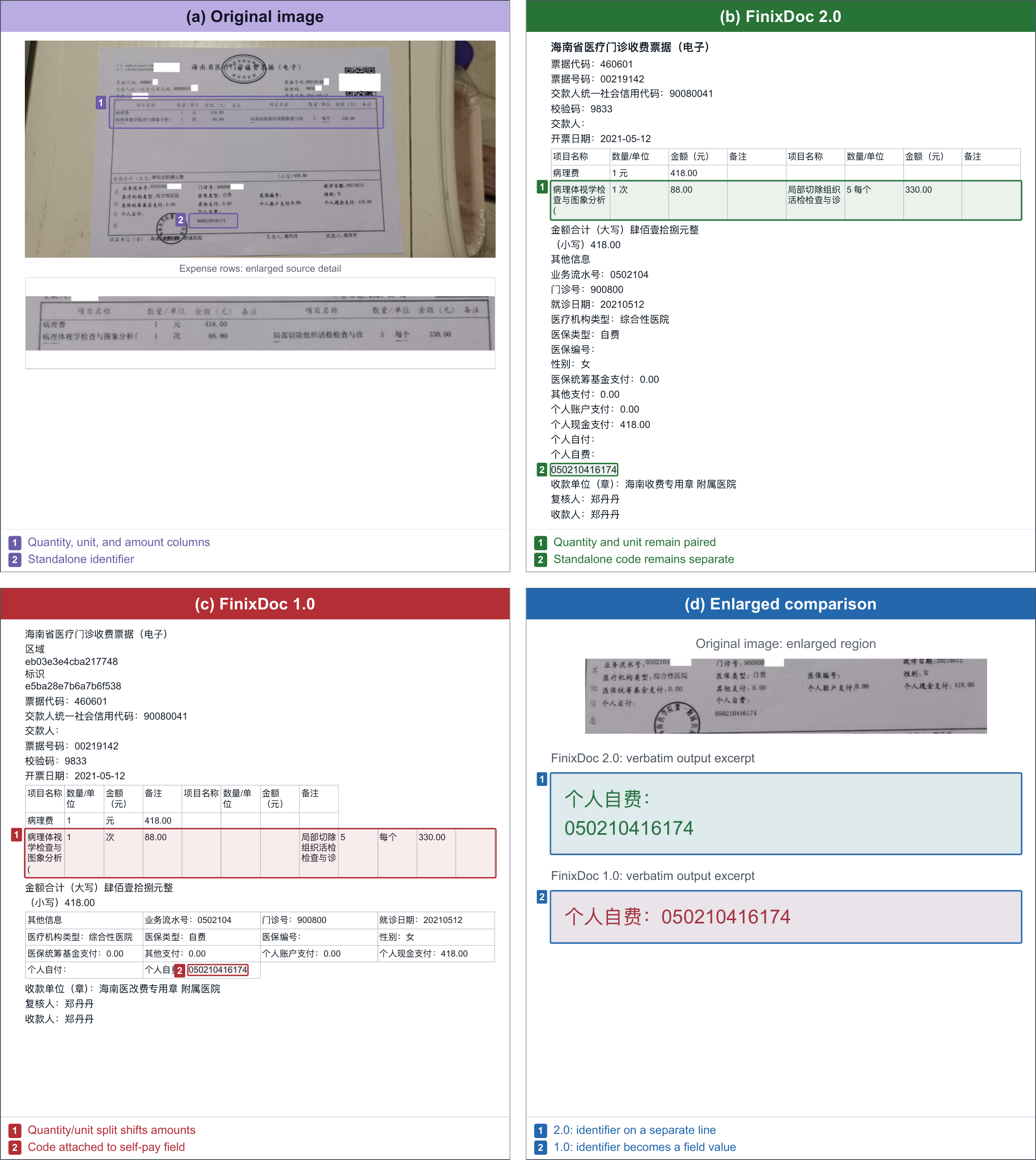}
  \caption{\textbf{FinixDoc 1.0 versus 2.0: field associations in a photographed outpatient receipt.}
    The expense table groups quantity and unit in one column, and the standalone identifier \texttt{050210416174} appears below the settlement fields.
    FinixDoc 2.0 retains the quantity--unit grouping and emits the identifier separately.
    FinixDoc 1.0 splits quantity and unit into separate cells, shifting amounts away from their headers, and appends the identifier to the personal self-pay field.
    Panels (b) and (c) show complete recorded outputs; panel (d) magnifies the source region and quotes the relevant outputs verbatim.
    Source case: I-4.}
  \label{fig:qualitative-v1-alignment}
\end{figure}

\begin{figure}[!htbp]
  \centering
  \includegraphics[width=0.94\textwidth]{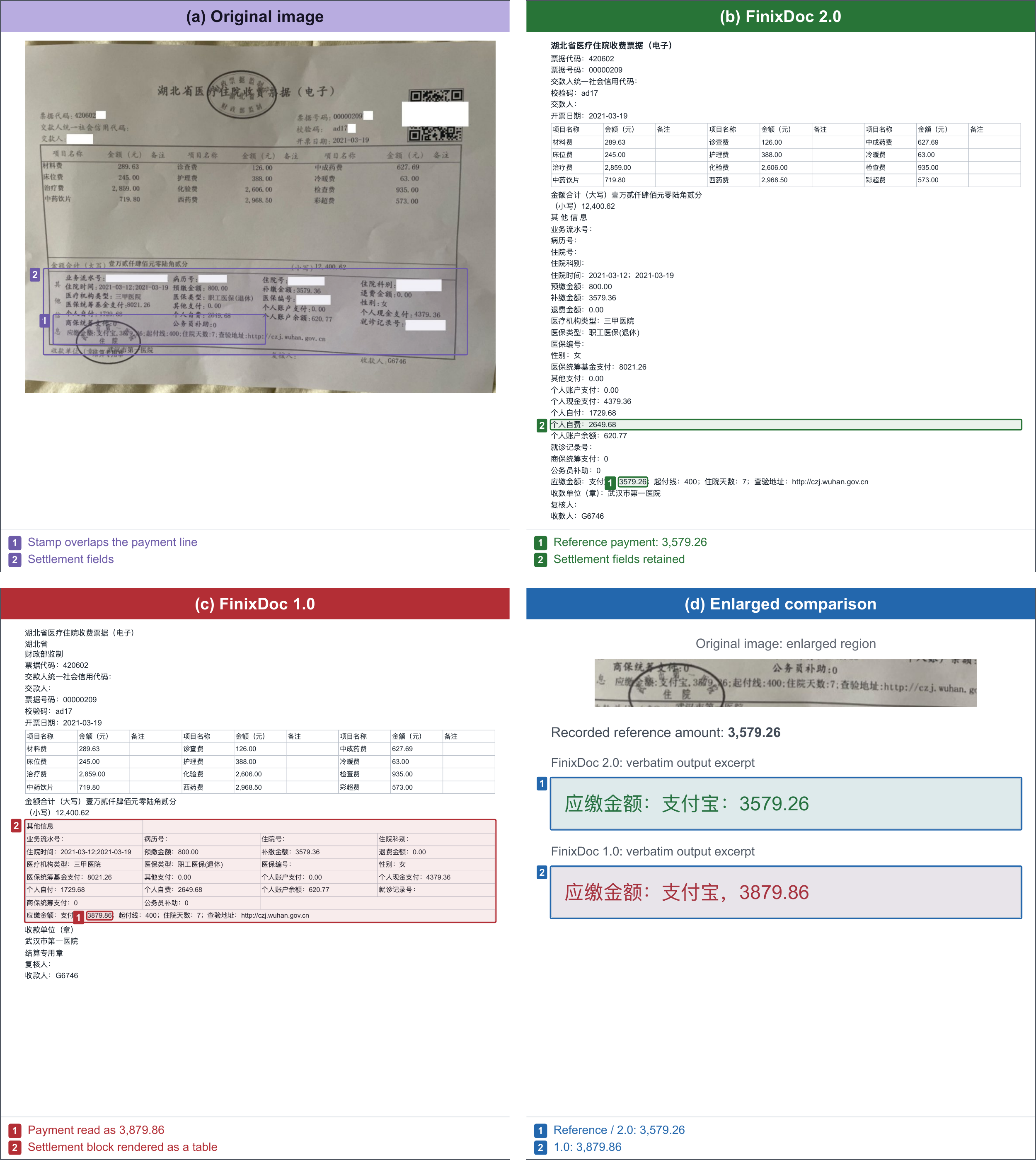}
  \caption{\textbf{FinixDoc 1.0 versus 2.0: payment transcription under stamp occlusion.}
    A hospital stamp overlaps the payment line in this photographed inpatient receipt.
    The recorded reference transcription gives 3,579.26 for this field.
    FinixDoc 2.0 reproduces that value, whereas FinixDoc 1.0 transcribes 3,879.86.
    Both page outputs retain much of the expense table, making this local numerical difference important to inspect alongside overall structural similarity.
    Panel (d) shows an enlarged source region and verbatim output excerpts; panels (b) and (c) retain the complete recorded page outputs.
    Source case: I-5.}
  \label{fig:qualitative-v1-payment}
\end{figure}

\begin{figure}[!htbp]
  \centering
  \includegraphics[width=0.94\textwidth]{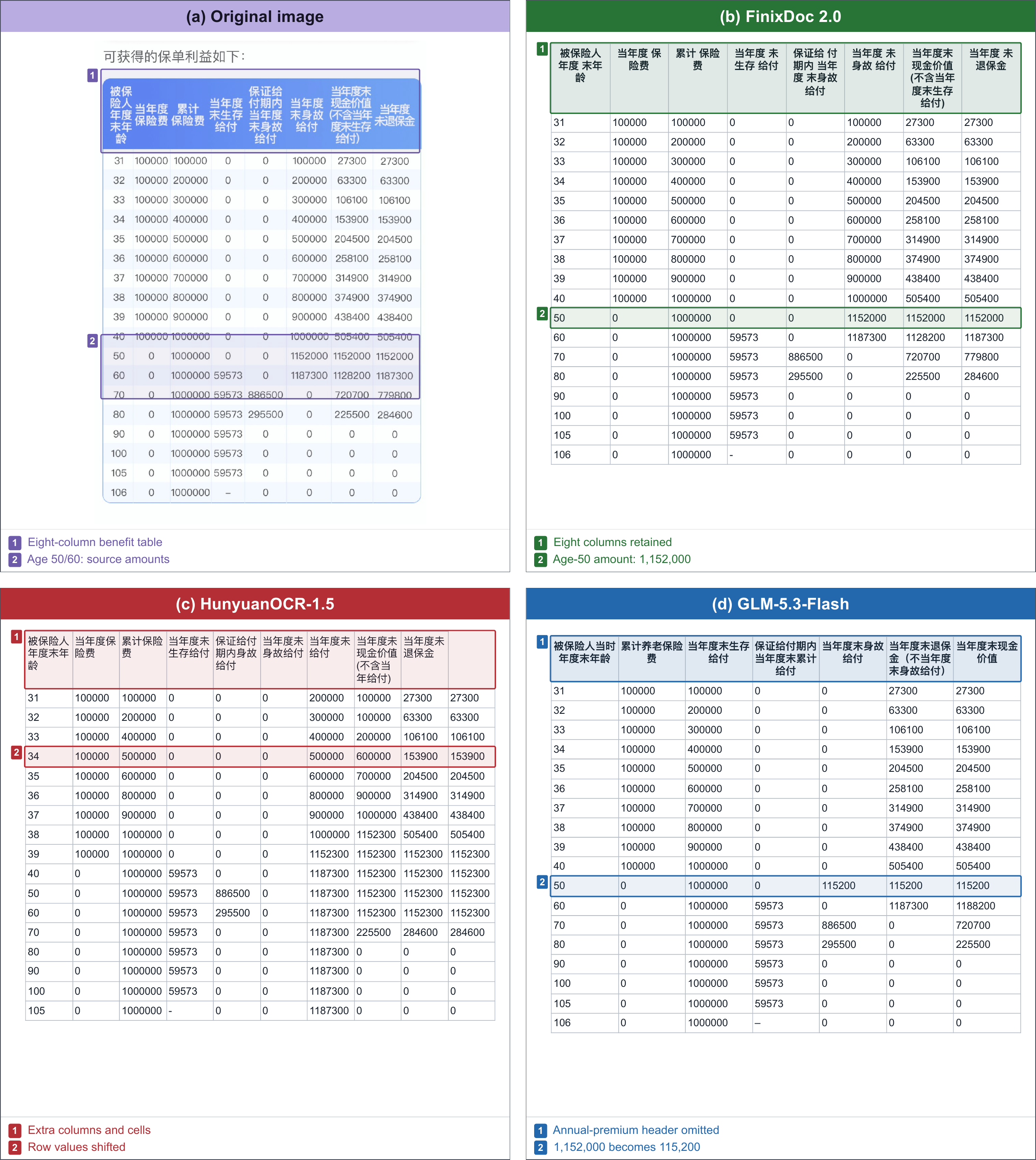}
  \caption{\textbf{FinixDigital: column alignment in a benefit illustration.}
    The source region contains eight columns linking policyholder age to premiums and benefits.
    FinixDoc 2.0 retains this grid and the age-50 value of 1,152,000.
    HunyuanOCR-1.5 introduces additional header and data cells and shifts values across rows and columns;
    for example, the cumulative premium at age 34 becomes 500,000 instead of 400,000.
    GLM-5.3-Flash omits the annual-premium header and transcribes the age-50 benefit as 115,200.
    Source case: II-1.}
  \label{fig:qualitative-benefit-table}
\end{figure}

\begin{figure}[!htbp]
  \centering
  \includegraphics[width=0.94\textwidth]{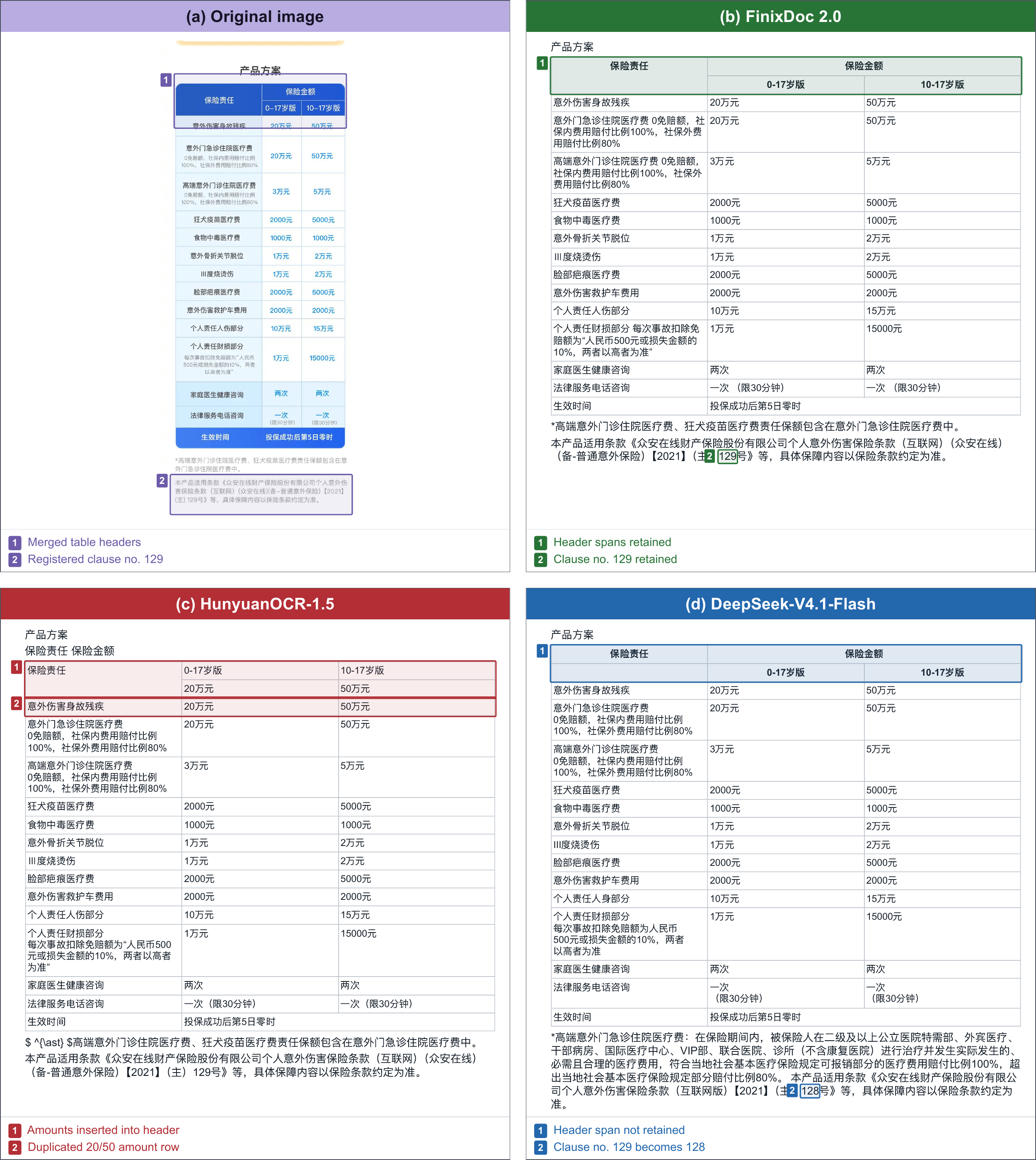}
  \caption{\textbf{FinixDigital: merged headers and clause identifiers.}
    This excerpt combines an insurance-plan table with its qualifying notes.
    FinixDoc 2.0 retains the two-level header, row associations, and registered clause number 129.
    HunyuanOCR-1.5 places a 20/50 amount row within the header area and repeats it in the first benefit row.
    DeepSeek-V4.1-Flash represents the header using an extra empty cell and transcribes the referenced clause number as 128.
    The latter changes a document identifier even though much of the table remains readable.
    Source case: II-2.}
  \label{fig:qualitative-policy-structure}
\end{figure}

\begin{figure}[!htbp]
  \centering
  \includegraphics[width=0.94\textwidth]{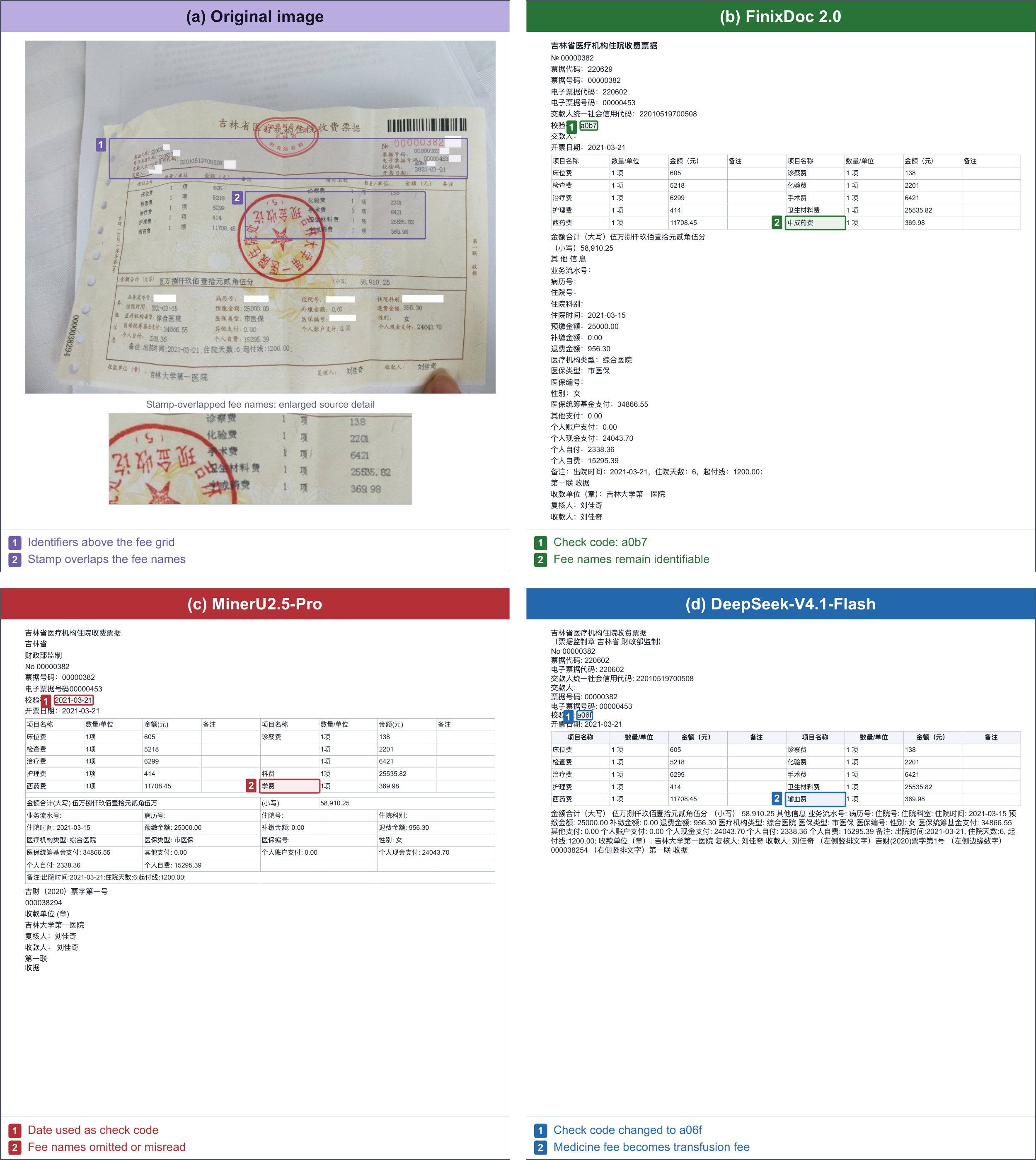}
  \caption{\textbf{FinixPhoto: identifiers and fee names under stamp occlusion.}
    The photographed receipt contains a large stamp over several fee names. The source panel includes an enlarged view of this region; model panels show the recorded page outputs.
    FinixDoc 2.0 retains check code \texttt{a0b7} and the fee name associated with 369.98.
    MinerU2.5-Pro substitutes the issue date for the check code and omits or misreads several fee names.
    DeepSeek-V4.1-Flash changes the check code to \texttt{a06f} and labels the Chinese-medicine charge as a transfusion fee.
    Source case: II-5.}
  \label{fig:qualitative-stamp-occlusion}
\end{figure}

Figures~\ref{fig:qualitative-v1-alignment}--\ref{fig:qualitative-stamp-occlusion} compare recorded predictions on selected FinixDigital and FinixPhoto pages. Source-image crops and output excerpts focus on corresponding regions. Model outputs use a shared rendering style and scale within each comparison, retaining their recorded cell content and spans; numbered boxes identify specific differences.

The first two examples directly compare FinixDoc 2.0 with FinixDoc 1.0 on camera-captured medical receipts. They illustrate improvements in preserving quantity--unit--amount associations, keeping standalone identifiers separate from monetary fields, and transcribing a payment value under stamp occlusion. Both model outputs are shown in full, with enlarged source regions and verbatim excerpts highlighting the differences. The remaining three examples compare FinixDoc 2.0 with external specialized parsers and general-purpose models.

\FloatBarrier

\clearpage
\FloatBarrier

\clearpage
\FloatBarrier

\clearpage
\FloatBarrier

\clearpage
\FloatBarrier

\clearpage
\section{Generation Stability by Subset}
\label{app:subset-stability}
\setcounter{table}{0}

Table~\ref{tab:appendix-subset-stability} decomposes Table~\ref{tab:vl-stability} by document subset. Entries give page counts and rates under the same Loop and R2M definitions. FinixInner rates are computed after summing counts and evaluation denominators across its two partitions.

\begin{table}[!htbp]
\centering
\captionsetup{width=\textwidth}
\caption{\textbf{Loop and R2M results by document subset; lower is better.}}
\label{tab:appendix-subset-stability}
\footnotesize
\setlength{\tabcolsep}{2pt}
\renewcommand{\arraystretch}{1.0}
\begin{tabularx}{\textwidth}{p{0.25\textwidth}*{6}{>{\centering\arraybackslash}X}}
\toprule
Model & \multicolumn{2}{c}{FinixDigital} & \multicolumn{2}{c}{FinixPhoto} & \multicolumn{2}{c}{FinixInner} \\
\cmidrule(lr){2-3}\cmidrule(lr){4-5}\cmidrule(lr){6-7}
 & Loop & R2M & Loop & R2M & Loop & R2M \\
\midrule
\rowcolor{black!4}[0pt][0pt]
\multicolumn{7}{@{}l@{}}{\strut\hspace{4pt}\textcolor{black!65}{\textit{Specialized OCR and document-parsing models}}} \\
OXR-1.0 & \textbf{0 (0.00\%)} & \textbf{0 (0.00\%)} & 5 (1.67\%) & 6 (2.01\%) & 2 (0.44\%) & 1 (0.22\%) \\
DeepSeek-OCR-2 & 5 (1.00\%) & 6 (1.20\%) & 12 (4.01\%) & 10 (3.34\%) & 12 (2.63\%) & 11 (2.41\%) \\
GLM-OCR & 1 (0.20\%) & \textbf{0 (0.00\%)} & 6 (2.00\%) & 1 (0.33\%) & \textbf{0 (0.00\%)} & \textbf{0 (0.00\%)} \\
dots.mocr & \textbf{0 (0.00\%)} & \textbf{0 (0.00\%)} & \textbf{0 (0.00\%)} & 3 (1.01\%) & \textbf{0 (0.00\%)} & 1 (0.22\%) \\
Xiaomi-OCR-0 & \textbf{0 (0.00\%)} & \textbf{0 (0.00\%)} & 1 (0.33\%) & \textbf{0 (0.00\%)} & \textbf{0 (0.00\%)} & \textbf{0 (0.00\%)} \\
PaddleOCR-VL-1.8 & \textbf{0 (0.00\%)} & \textbf{0 (0.00\%)} & 11 (3.67\%) & 14 (4.67\%) & 1 (0.22\%) & 1 (0.22\%) \\
TeleOCR & 3 (0.60\%) & \textbf{0 (0.00\%)} & 23 (7.72\%) & 1 (0.34\%) & 8 (1.75\%) & 2 (0.44\%) \\
HunyuanOCR-1.5 & \textbf{0 (0.00\%)} & \textbf{0 (0.00\%)} & \textbf{0 (0.00\%)} & \textbf{0 (0.00\%)} & \textbf{0 (0.00\%)} & \textbf{0 (0.00\%)} \\
MinerU2.5-Pro (std) & \textbf{0 (0.00\%)} & \textbf{0 (0.00\%)} & 4 (1.35\%) & 1 (0.34\%) & 2 (0.44\%) & \textbf{0 (0.00\%)} \\
OvisOCR3 & \textbf{0 (0.00\%)} & \textbf{0 (0.00\%)} & \textbf{0 (0.00\%)} & 5 (1.67\%) & \textbf{0 (0.00\%)} & \textbf{0 (0.00\%)} \\
\midrule
\rowcolor{black!4}[0pt][0pt]
\multicolumn{7}{@{}l@{}}{\strut\hspace{4pt}\textcolor{black!65}{\textit{General-purpose multimodal models}}} \\
Qwen4-35B-A3B & \textbf{0 (0.00\%)} & \textbf{0 (0.00\%)} & 2 (0.67\%) & \textbf{0 (0.00\%)} & 1 (0.22\%) & \textbf{0 (0.00\%)} \\
DeepSeek-V4.1-Flash & \textbf{0 (0.00\%)} & \textbf{0 (0.00\%)} & 1 (0.33\%) & \textbf{0 (0.00\%)} & 1 (0.22\%) & 1 (0.22\%) \\
Kimi-K3.1-Pro & \textbf{0 (0.00\%)} & 1 (0.20\%) & \textbf{0 (0.00\%)} & 3 (1.00\%) & 1 (0.22\%) & \textbf{0 (0.00\%)} \\
Hy4-flash & 1 (0.20\%) & 1 (0.20\%) & \textbf{0 (0.00\%)} & \textbf{0 (0.00\%)} & 1 (0.22\%) & 1 (0.22\%) \\
GLM-5.3-Flash & \textbf{0 (0.00\%)} & \textbf{0 (0.00\%)} & 5 (1.67\%) & \textbf{0 (0.00\%)} & 2 (0.44\%) & \textbf{0 (0.00\%)} \\
\midrule
\rowcolor{blue!8}
\textbf{FinixDoc-VL-2.0} & 1 (0.20\%) & \textbf{0 (0.00\%)} & \textbf{0 (0.00\%)} & \textbf{0 (0.00\%)} & \textbf{0 (0.00\%)} & \textbf{0 (0.00\%)} \\
\bottomrule
\end{tabularx}
\end{table}
\FloatBarrier

Several specialized parsers show their highest repetition rates on FinixPhoto: TeleOCR reaches a 7.72\% Loop rate, while PaddleOCR-VL-1.8 reaches a 4.67\% R2M rate. This pattern suggests that camera-captured inputs are a demanding setting for generation stability. FinixDoc-VL-2.0 produces one Loop page in FinixDigital (0.20\%) and no other Loop or R2M pages across the three subsets. HunyuanOCR-1.5 also has zero rates throughout, underscoring the value of assessing these stability results alongside parsing quality in Appendix~\ref{app:parsing-results}.

\clearpage
\section{Inference Latency and Runtime Breakdown}
\label{app:inference-details}
\setcounter{table}{0}

Tables~\ref{tab:appendix-latency} and~\ref{tab:appendix-runtime-breakdown} expand the efficiency results in Section~\ref{sec:vl-evaluation}. TTFT is time to first token; page latency covers the measured end-to-end processing of a page. P50 and P95 summarize the observed per-page distributions. API timings include remote service and network effects.

\begin{table}[!htbp]
\centering
\captionsetup{width=0.90\textwidth}
\caption{\textbf{Per-page latency and end-to-end throughput.}}
\label{tab:appendix-latency}
\small
\setlength{\tabcolsep}{4pt}
\renewcommand{\arraystretch}{1.0}
\begin{tabularx}{0.90\textwidth}{p{0.26\textwidth}*{5}{>{\centering\arraybackslash}X}}
\toprule
Model & \multicolumn{2}{c}{TTFT /s $\downarrow$} & \multicolumn{2}{c}{Page latency /s $\downarrow$} & \shortstack{Pages/min\\$\uparrow$} \\
\cmidrule(lr){2-3}\cmidrule(lr){4-5}
 & P50 & P95 & P50 & P95 & \\
\midrule
\rowcolor{black!4}[0pt][0pt]
\multicolumn{6}{@{}l@{}}{\strut\hspace{4pt}\textcolor{black!65}{\textit{Specialized OCR and document-parsing models}}} \\
OXR-1.0 & 0.781 & 1.863 & 2.220 & 4.748 & 21.24 \\
DeepSeek-OCR-2 & 0.242 & 0.332 & 1.656 & 3.181 & 30.13 \\
GLM-OCR & 0.670 & 1.426 & 1.413 & 2.516 & 36.37 \\
dots.mocr & 0.653 & 5.612 & 4.660 & 14.768 & 8.84 \\
Xiaomi-OCR-0 & 0.681 & 1.388 & 3.297 & 6.182 & 16.42 \\
PaddleOCR-VL-1.8 & 0.547 & 1.122 & 1.519 & 3.468 & 31.35 \\
TeleOCR & 1.281 & 2.519 & 25.535 & 54.054 & 1.97 \\
HunyuanOCR-1.5 & 0.299 & 2.748 & 1.374 & 4.076 & 31.58 \\
MinerU2.5-Pro (std) & 0.846 & 1.626 & 2.844 & 5.097 & 18.05 \\
OvisOCR3 & 0.176 & 0.997 & 1.743 & 5.111 & 21.45 \\
\midrule
\rowcolor{black!4}[0pt][0pt]
\multicolumn{6}{@{}l@{}}{\strut\hspace{4pt}\textcolor{black!65}{\textit{General-purpose multimodal models}}} \\
Qwen4-35B-A3B & 0.599 & 1.255 & 3.087 & 9.215 & 13.65 \\
DeepSeek-V4.1-Flash & 1.689 & 2.818 & 6.238 & 13.487 & 7.99 \\
Kimi-K3.1-Pro & 1.699 & 4.139 & 6.907 & 18.294 & 6.45 \\
Hy4-flash & 0.905 & 1.907 & 4.284 & 11.287 & 10.32 \\
GLM-5.3-Flash & 1.045 & 3.046 & 8.126 & 25.732 & 5.55 \\
\midrule
\rowcolor{blue!8}
\textbf{FinixDoc-VL-2.0} & \textbf{0.110} & \textbf{0.322} & \textbf{0.591} & \textbf{0.852} & \textbf{95.47} \\
\bottomrule
\end{tabularx}
\end{table}
\FloatBarrier

\begin{table}[!htbp]
\centering
\captionsetup{width=\textwidth}
\caption{\textbf{Recorded runtime components for the full workload.}}
\label{tab:appendix-runtime-breakdown}
\footnotesize
\setlength{\tabcolsep}{3pt}
\renewcommand{\arraystretch}{1.0}
\begin{tabularx}{\textwidth}{p{0.27\textwidth}*{3}{>{\centering\arraybackslash}X}r}
\toprule
Model & TTFT & Decode & Other & Total /s \\
 & \multicolumn{3}{c}{Seconds (share of end-to-end time)} & \\
\midrule
\rowcolor{black!4}[0pt][0pt]
\multicolumn{5}{@{}l@{}}{\strut\hspace{4pt}\textcolor{black!65}{\textit{Specialized OCR and document-parsing models}}} \\
OXR-1.0 & 1109.40 (31.2\%) & 1798.94 (50.7\%) & 642.34 (18.1\%) & 3550.67 \\
DeepSeek-OCR-2 & 297.30 (11.9\%) & 1794.73 (71.7\%) & 411.13 (16.4\%) & 2503.16 \\
GLM-OCR & 928.34 (44.8\%) & 655.02 (31.6\%) & 490.16 (23.6\%) & 2073.52 \\
dots.mocr & 1532.80 (18.0\%) & 6029.42 (70.7\%) & 971.58 (11.4\%) & 8533.81 \\
Xiaomi-OCR-0 & 915.98 (19.9\%) & 1675.72 (36.5\%) & 2001.14 (43.6\%) & 4592.83 \\
PaddleOCR-VL-1.8 & 749.98 (31.2\%) & 1266.28 (52.6\%) & 389.66 (16.2\%) & 2405.91 \\
TeleOCR & 1739.46 (4.5\%) & 35906.58 (93.7\%) & 691.96 (1.8\%) & 38338.00 \\
HunyuanOCR-1.5 & 716.42 (30.0\%) & 580.95 (24.3\%) & 1090.69 (45.7\%) & 2388.05 \\
MinerU2.5-Pro (std) & 1142.53 (27.3\%) & 2054.11 (49.2\%) & 981.47 (23.5\%) & 4178.11 \\
OvisOCR3 & 354.92 (10.1\%) & 2217.39 (63.1\%) & 943.15 (26.8\%) & 3515.45 \\
\midrule
\rowcolor{black!4}[0pt][0pt]
\multicolumn{5}{@{}l@{}}{\strut\hspace{4pt}\textcolor{black!65}{\textit{General-purpose multimodal models}}} \\
Qwen4-35B-A3B & 843.45 (15.3\%) & 3988.33 (72.2\%) & 691.89 (12.5\%) & 5523.68 \\
DeepSeek-V4.1-Flash & 2113.12 (22.4\%) & 6632.56 (70.2\%) & 699.19 (7.4\%) & 9444.86 \\
Kimi-K3.1-Pro & 2634.96 (22.5\%) & 8360.67 (71.5\%) & 699.91 (6.0\%) & 11695.54 \\
Hy4-flash & 1299.89 (17.8\%) & 5316.71 (72.7\%) & 691.68 (9.5\%) & 7308.28 \\
GLM-5.3-Flash & 1925.94 (14.2\%) & 10971.38 (80.7\%) & 698.34 (5.1\%) & 13595.66 \\
\midrule
\rowcolor{blue!8}
\textbf{FinixDoc-VL-2.0} & 167.99 (21.3\%) & 195.96 (24.8\%) & 426.07 (53.9\%) & 790.02 \\
\bottomrule
\end{tabularx}
\end{table}
\FloatBarrier

FinixDoc-VL-2.0 has a median page latency of 0.591 seconds and a P95 of 0.852 seconds. Its recorded runtime comprises 21.3\% TTFT, 24.8\% decoding, and 53.9\% other overhead. The remaining end-to-end cost therefore warrants attention alongside further decoder acceleration. ``Other denotes the residual overhead recorded outside TTFT and decoding.

\clearpage
\section{Inference Configurations and DFlash2 Evaluation}
\label{app:inference-configurations}
\setcounter{table}{0}

\subsection{Recorded Inference Configurations}
\label{app:inference-settings}

Table~\ref{tab:appendix-inference-configurations} summarizes the recorded inference recipes for specialized parsers and FinixDoc-VL. Measurements use one NVIDIA H20 and request concurrency $C=1$. MTP denotes multi-token prediction.

\begin{table}[!htbp]
\centering
\captionsetup{width=\textwidth}
\caption{\textbf{Inference engines and decoding settings.}}
\label{tab:appendix-inference-configurations}
\small
\setlength{\tabcolsep}{4pt}
\renewcommand{\arraystretch}{1.0}
\begin{tabularx}{\textwidth}{p{0.25\textwidth}p{0.15\textwidth}X}
\toprule
Model & Engine/access & Recorded configuration \\
\midrule
\rowcolor{black!4}[0pt][0pt]
\multicolumn{3}{@{}l@{}}{\strut\hspace{4pt}\textcolor{black!65}{\textit{Specialized OCR and document-parsing models}}} \\
OXR-1.0 & vLLM & D-FINE layout analysis; region-wise serial inference. \\
DeepSeek-OCR-2 & vLLM & Autoregressive decoding; \texttt{crop\_mode=True}. \\
GLM-OCR & vLLM & Region-wise serial inference; official MTP with three candidate tokens. \\
dots.mocr & vLLM & Full-page autoregressive decoding. \\
Xiaomi-OCR-0 & vLLM & PP-DocLayoutV3 layout analysis; region-wise serial inference. \\
PaddleOCR-VL-1.8 & vLLM & PP-DocLayoutV4 with PaddleX 3.8; region-wise serial inference. \\
TeleOCR & Transformers & Region-wise serial autoregressive decoding. \\
HunyuanOCR-1.5 & vLLM & Official HunyuanOCR-1.5-dflash, $k=15$; official tail-repetition early stopping. \\
MinerU2.5-Pro (std) & -- & Standard parsing mode. \\
OvisOCR3 & vLLM & Full-page autoregressive decoding. \\
\midrule
\rowcolor{blue!8}
\textbf{FinixDoc-VL-2.0} & SGLang & DFlash2 B16/W16; OTSL7 full-page transcription. \\
\bottomrule
\end{tabularx}
\end{table}
\FloatBarrier

These measurements compare complete inference recipes, including layout analysis, cropping, and acceleration when present.
\subsection{Controlled DFlash2 Comparison}
\label{app:controlled-decoding}

This experiment freezes the Parser after UL Refinement and compares standard autoregressive decoding with DFlash2 on one NVIDIA H20, at batch size 1 with deterministic decoding. Both methods process the same workload. Quality scores in this experiment describe the fixed UL-stage target and differ from those of the release checkpoint in Table~\ref{tab:vl-quality}.

\begin{table}[!htbp]
\centering
\captionsetup{width=\textwidth}
\caption{\textbf{Controlled decoding speed, output quality, and generation stability.}}
\label{tab:appendix-controlled-decoding}
\small
\setlength{\tabcolsep}{4pt}
\renewcommand{\arraystretch}{1.0}
\begin{tabularx}{\textwidth}{p{0.54\textwidth}*{2}{>{\centering\arraybackslash}X}}
\toprule
Metric & Standard decoding & DFlash2 \\
\midrule
Study aggregate quality $\uparrow$ & 87.11 & 87.15 \\
Text similarity $\uparrow$ & 91.22 & 91.24 \\
Table TEDS $\uparrow$ & 81.20 & 81.27 \\
Reading-order similarity $\uparrow$ & 88.92 & 88.95 \\
Loop pages $\downarrow$ & 3 & 3 \\
R2M pages $\downarrow$ & 0 & 0 \\
Excess 4-gram repetition, P95 $\downarrow$ & 0.0407 & 0.0407 \\
\midrule
Mean post-first-token decoding (tokens/s) $\uparrow$ & 632 & 2,240 \\
Generation-window throughput (tokens/s) $\uparrow$ & 507 & 1,211 \\
Generation-window elapsed time /s $\downarrow$ & 1,444 & 605 \\
Draft acceptance $\uparrow$ & -- & 82.8\% \\
\bottomrule
\end{tabularx}
\end{table}
\FloatBarrier

DFlash2 raises mean post-first-token decoding speed by $3.54\times$ and reduces generation-window elapsed time by $2.39\times$, with 82.8\% draft acceptance. The generation window excludes image loading, preprocessing, and output conversion. Both methods produce three Loop pages and zero R2M pages, with the same P95 excess 4-gram repetition.

Token IDs differ on 42 pages (3.34\%); their effect on transcription meaning has not been assessed page by page. Three workload images also occur in the training set and remain included in these workload-level quality statistics.

\clearpage
\section{Benchmark Difficulty Construction}
\label{app:benchmark-construction}
\setcounter{table}{0}

The long-image and oversized-table subsets instantiate three difficulty families: reasoning, information acquisition, and distractors. Tables~\ref{tab:appendix-long-image-difficulty} and~\ref{tab:appendix-table-difficulty} list their respective construction requirements.

\subsection{Long Images}

\begin{table}[!htbp]
  \centering
  \caption{\textbf{Difficulty construction for long images of contract terms.}}
  \label{tab:appendix-long-image-difficulty}
  \small
  \setlength{\tabcolsep}{4pt}
  \renewcommand{\arraystretch}{1.18}
  \begin{tabularx}{\textwidth}{@{}p{0.17\textwidth}p{0.24\textwidth}X@{}}
    \toprule
    Family & Construction & Requirement \\
    \midrule
    Reasoning & Multi-step calculation & Require multiple verifiable numerical steps, with every input available in the image. \\
    & Multi-condition filtering & Apply several conditions successively to identify a unique candidate. \\
    & Ranking & Order document entries by time or magnitude before answering. \\
    & Inverse lookup & Given an outcome, locate the unique conditions that produce it. \\
    & Exclusion conditions & Eliminate similar candidates to identify the correct one. \\
    \midrule
    Information\newline acquisition & Cross-region evidence & Require evidence from at least two sections or regions, each necessary for the answer. \\
    & Cross-table evidence & Compare values from at least two tables. \\
    & Cross-modal evidence & Combine body text with tables or graphical symbols. \\
    & Footnote dependence & Place decisive evidence in fine-print footnotes or table notes rather than the body text. \\
    \midrule
    Distractors & Similar entities & Distinguish closely related entities, such as conditions or parties, using document definitions. \\
    & Similar values & Introduce nearby numerical values that require exact source verification. \\
    & Years and dates & Select the correct reporting period or date among similar alternatives. \\
    & Units & Require attention to unit conversions or measurement conventions. \\
    \bottomrule
  \end{tabularx}
\end{table}

\FloatBarrier
\clearpage
\subsection{Oversized Table Images}

\begin{table}[!htbp]
  \centering
  \caption{\textbf{Difficulty construction for oversized cash-value table images.}}
  \label{tab:appendix-table-difficulty}
  \small
  \setlength{\tabcolsep}{4pt}
  \renewcommand{\arraystretch}{1.18}
  \begin{tabularx}{\textwidth}{@{}p{0.17\textwidth}p{0.24\textwidth}X@{}}
    \toprule
    Family & Construction & Requirement \\
    \midrule
    Reasoning & Multi-step calculation & Use verifiable steps such as cash-value differences, ratios, comparison with cumulative premiums, or basis conversion; all inputs must be in the table. \\
    & Multi-condition filtering & Combine parameter-block conditions, such as sex, payment period, and table title, with row and column conditions to identify a unique target. \\
    & Ranking & Rank cash values across selected rows or columns. \\
    & Inverse lookup & Find the unique year, age, or other condition for a target value; resolve repeated values using the question's constraints. \\
    \midrule
    Information\newline acquisition & Distant row regions & Require evidence from widely separated rows, such as early and late policy years, with intervening distractors. \\
    & Cross-table evidence & Compare values from at least two tables within the image. \\
    & Parameter--table binding & Select the applicable table using the specified sex, payment period, coverage period, benefit start age, or other parameters. \\
    & Blank-region boundaries & Require interpretation of blank regions or row endings as part of the evidence. \\
    \midrule
    Distractors & Row-axis confusion & Distinguish numerical axes such as policy year and issue age, including transposed tables. \\
    & Similar values & Resolve nearly identical cash values in the same or neighboring rows. \\
    & Basis conversion & Apply the stated basis, such as values per 1,000 units of premium or sum assured, rather than using raw numbers. \\
    & Neighboring tables & Distinguish adjacent tables whose parameter combinations differ by only one variable. \\
    \bottomrule
  \end{tabularx}
\end{table}

\FloatBarrier

\end{document}